\documentclass[11pt]{article}

\usepackage[preprint]{acl}

\usepackage{times}
\usepackage{latexsym}
\usepackage{amsmath}
\usepackage{booktabs}
\usepackage{graphicx}
\usepackage{caption}
\usepackage{subcaption}
\graphicspath{{figures/}{figures/rpc/}}
\usepackage{float}
\usepackage{etoolbox}

\usepackage{tikz}
\usetikzlibrary{arrows.meta, positioning, fit, backgrounds}
\definecolor{rpcfill}{HTML}{EEEDFE}
\definecolor{rpcline}{HTML}{534AB7}
\definecolor{rpctext}{HTML}{26215C}
\definecolor{psffill}{HTML}{E1F5EE}
\definecolor{psfline}{HTML}{0F6E56}
\definecolor{psftext}{HTML}{04342C}
\definecolor{neutfill}{HTML}{F1EFE8}
\definecolor{neutline}{HTML}{5F5E5A}
\definecolor{neuttext}{HTML}{2C2C2A}
\definecolor{coralfill}{HTML}{FAECE7}
\definecolor{coralline}{HTML}{993C1D}
\definecolor{coraltext}{HTML}{4A1B0C}
\definecolor{amberfill}{HTML}{FAEEDA}
\definecolor{amberline}{HTML}{854F0B}
\definecolor{ambertext}{HTML}{412402}
\usepackage[T1]{fontenc}
\usepackage[utf8]{inputenc}
\usepackage{microtype}
\usepackage{inconsolata}
\usepackage{xurl}
\usepackage{amssymb}

\title{LLM Capability Is Not a Scalar: Measuring the Shape of
Reasoning-Model Behavior with Path Consistency and Sampling Fingerprints}

\author{
  Akash Bonagiri \\
  \texttt{\small sbonagiri@ucdavis.edu}
  \And
  Clara Ogus \\
  \texttt{\small coogus@ucdavis.edu}
  \And
  Saee Patil \\
  \texttt{\small sppatil@ucdavis.edu}
  \AND
  Vincent Xayasak \\
  \texttt{\small vxxayasak@ucdavis.edu}
  \And
  Varsha Sivaprakash \\
  \texttt{\small varsivaprakash@ucdavis.edu}
  \And
  Angelina Lai \\
  \texttt{\small amlai@ucdavis.edu}
  \AND
  Shlok Khare \\
  \texttt{\small sskhare@ucdavis.edu}
  \And
  Setareh Rafatirad \\
  \texttt{\small srafatirad@ucdavis.edu}
  \And
  Houman Homayoun \\
  \texttt{\small hhomayoun@ucdavis.edu}
  \AND
  \normalfont Department of Computer Science \\
  \normalfont University of California, Davis, CA, USA
}

\begin{document}

\makeatletter

\patchcmd{\@maketitle}
  {\vbox to \titlebox}
  {\vbox}
  {}{\PackageWarning{title}{Height patch failed}}

\patchcmd{\@maketitle}
  {\vskip 0.25in plus 1fil minus 0.125in}
  {\vskip 5pt}
  {}{\PackageWarning{title}{Spacing patch failed}}

\makeatother

\maketitle

\begin{abstract}
Reasoning models are compared almost entirely by a single accuracy number,
typically Pass@1 on a benchmark. But this number is a lossy projection: it
collapses how a model produces an answer down to whether its first attempt is
correct, discarding information that bears directly on deployment. We show that
this lost structure is real by holding accuracy fixed and asking what still
varies: two models with nearly identical Pass@1 can differ sharply in how
\emph{consistently} they reason across repeated attempts, and in how their
accuracy \emph{scales} as attempts accumulate. We introduce two complementary
instruments for measuring it. \textbf{Reasoning Path Consistency} (RPC)
quantifies how similar a model's reasoning paths are across repeated attempts,
along lexical, structural, and semantic axes, with preliminary human-alignment evidence for its semantic variant. \textbf{Parametric Sampling
Fingerprints} (PSF) fit a three-parameter curve to a model's Pass@$k$ trajectory,
summarizing how its accuracy grows with additional samples. Across sixteen models
and four reasoning benchmarks, models with matched Pass@1 diverge substantially
under both instruments-semantic path consistency differs by up to $0.17$, and
Pass@4 by up to $10$ percentage points capturing distinct dimensions of behavior. We release the code and a dataset of 14{,}536 reasoning attempts.
Capability, we argue, is
not a scalar: it has a shape, and measuring that shape reveals differences that
accuracy alone conceals.
\end{abstract}

\section{Introduction}

Pass@1 is a common summary of reasoning-model performance
\citep{li_beyond_2026, chen2021evaluatinglargelanguagemodels, paul2024benchmarksmetricsevaluationscode, pathak2026filteredreasoningscoreevaluating}.
It does not describe variation in returned reasoning text or the benefit of
additional attempts~\citep{2024largelanguagemonkeys}.
On AGIEval LSAT-AR, Claude-4.5-Sonnet and Gemini-2.5-Pro have similar observed
Pass@1 but differ by $0.168$ in semantic prefix consistency. On AIME 2025,
GPT-OSS-120B and GPT-5-mini have similar observed Pass@1 but differ by more than
ten percentage points in observed Pass@4. These comparisons motivate measuring
behavior alongside accuracy; they do not establish statistical equivalence in accuracy.

\begin{figure*}[t]
\centering
\footnotesize
\begin{tikzpicture}[
  font=\footnotesize,
  box/.style={rounded corners=3pt, draw, line width=0.5pt, align=center,
              inner sep=5pt, minimum height=8mm},
  grp/.style={rounded corners=6pt, draw, line width=0.6pt, inner sep=7pt},
  ar/.style={-{Stealth[length=5pt]}, line width=0.6pt, gray}
]


\node[box, fill=rpcfill, draw=rpcline, text=rpctext, minimum width=50mm] (rpcl) at (-5.2,0) {RPC-L $\cdot$ lexical $n$-gram overlap};
\node[box, fill=rpcfill, draw=rpcline, text=rpctext, minimum width=50mm] (rpcs) at (-5.2,-1.1) {RPC-S $\cdot$ step-type structure};
\node[box, fill=rpcfill, draw=rpcline, text=rpctext, minimum width=50mm] (rpcsem) at (-5.2,-2.3) {\textbf{RPC-Sem $\cdot$ semantic}\\ primary, human-assessed};

\node[box, fill=psffill, draw=psfline, text=psftext, minimum width=50mm] (psfa) at (5.2,0) {$\alpha$ $\cdot$ first-attempt accuracy};
\node[box, fill=psffill, draw=psfline, text=psftext, minimum width=50mm] (psfb) at (5.2,-1.1) {$\beta$ $\cdot$ fitted asymptote};
\node[box, fill=psffill, draw=psfline, text=psftext, minimum width=50mm] (psfg) at (5.2,-2.3) {\textbf{$\gamma$ $\cdot$ approach rate}\\ Pass@$k$ saturation};

\begin{scope}[on background layer]
  \node[grp, draw=rpcline, fill=rpcfill, fill opacity=0.2,
        fit=(rpcl)(rpcsem)] (rpcbox) {};
  \node[grp, draw=psfline, fill=psffill, fill opacity=0.2,
        fit=(psfa)(psfg)] (psfbox) {};
\end{scope}
\node[text=rpctext, font=\footnotesize\bfseries, anchor=south] at (rpcbox.north) {RPC - path consistency};
\node[text=psftext, font=\footnotesize\bfseries, anchor=south] at (psfbox.north) {PSF - sampling fingerprint};

\node[box, fill=neutfill, draw=neutline, text=neuttext, minimum width=58mm] (data) at (0,2.4) {\textbf{Repeated attempts}\\ 16 models, 4 benchmarks, $k{=}4$};

\node[box, fill=coralfill, draw=coralline, text=coraltext, minimum width=62mm] (indep) at (0,-4.2) {\textbf{Linear association} \quad $\gamma$ vs RPC: $|r|\le 0.13$};
\node[box, fill=amberfill, draw=amberline, text=ambertext, minimum width=62mm] (find) at (0,-5.3) {\textbf{Matched-Pass@1 divergence} \quad RPC-Sem up to 0.17 $\cdot$ Pass@4 up to 10\,pp};
\node[box, fill=neutfill, draw=neutline, text=neuttext, minimum width=70mm] (thesis) at (0,-6.4) {\textbf{Capability is not a scalar} - it has a measurable shape};

\draw[ar] (data.south) -- (rpcbox.north east);
\draw[ar] (data.south) -- (psfbox.north west);
\draw[ar] (rpcbox.south) |- (indep.west);
\draw[ar] (psfbox.south) |- (indep.east);
\draw[ar] (indep.south) -- (find.north);
\draw[ar] (find.south) -- (thesis.north);

\end{tikzpicture}
\caption{Overview of our approach. A single set of repeated model attempts
(sixteen models, four benchmarks, $k=4$) yields reasoning traces, which feed
\textbf{RPC} (lexical, structural, and semantic path consistency), and correctness
labels, which feed \textbf{PSF} (the $\alpha,\beta,\gamma$ sampling fingerprint).
The two instruments are weakly linearly associated in the analyzed subset and both reveal behavioral
divergence between models matched on Pass@1, supporting the thesis that capability
is not a scalar.}
\label{fig:architecture}
\end{figure*}
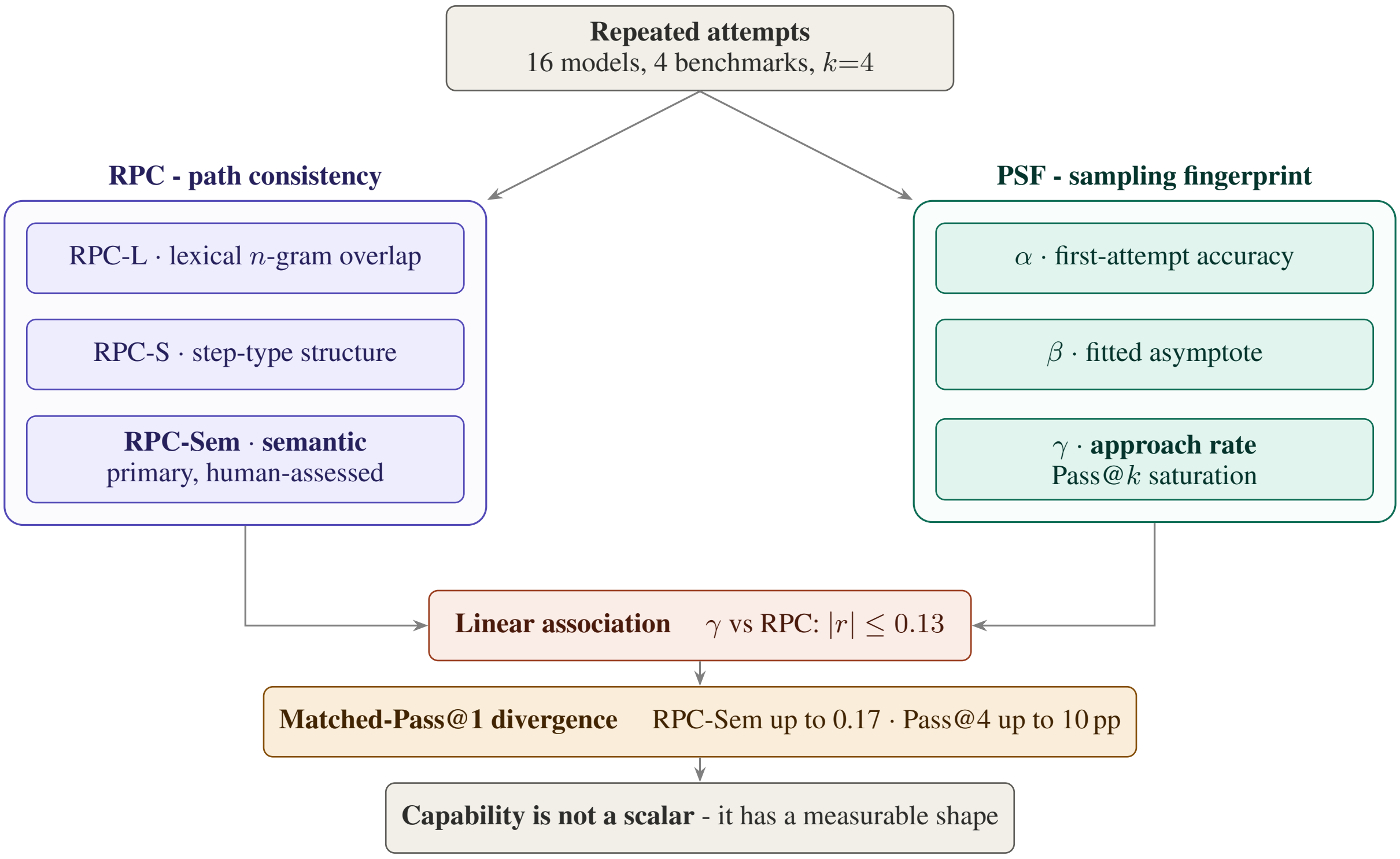

We argue that \emph{capability is not a scalar}: a model's behavior on a benchmark
has a shape that a single accuracy number cannot express, and that shape is
measurable. We introduce two complementary instruments for measuring it, and
Figure~\ref{fig:architecture} summarizes how they relate.

\paragraph{Reasoning Path Consistency (RPC).}
Given a model's reasoning traces across repeated attempts at the same problem, RPC
measures how similar those paths are, along three axes: lexical overlap
(\textsc{RPC-L}), structural similarity of step types (\textsc{RPC-S}), and
semantic similarity of step content (\textsc{RPC-Sem})~\citep{wang-etal-2026-chain}. The three axes are
correlated but distinct, and \textsc{RPC-Sem}, our primary axis, is assessed
against human judgments of whether two reasoning paths take ``the same approach''
(Spearman $\rho = 0.34$, $n=50$, $p=0.017$; protocol in
Appendix~\ref{app:rpc-details}).

\paragraph{Parametric Sampling Fingerprints (PSF).}
Given a model's empirical Pass@$k$ for $k = 1 \dots 4$, PSF fits the
three-parameter curve
$\text{Pass@}k = \alpha + (\beta - \alpha)\,(1 - e^{-\gamma (k-1)})$, where
$\alpha$ is first-attempt accuracy, $\beta$ is the asymptote fitted from $k = 1 \dots 4$, and
$\gamma$ governs how quickly the model approaches it. The fit closely follows the observed curves 
($\text{mean } R^2 = 0.96$ over non-degenerate fits), making the three parameters
a compact fingerprint~\citep{pasquini2025llmmapfingerprintinglargelanguage} of a model's sampling behavior.

\paragraph{Findings.}
Across sixteen models and four benchmarks (law, mathematics, graduate-level
science, and multi-modal reasoning), we find: \textbf{(1)} models with matched
Pass@1 diverge substantially in reasoning-path consistency, with semantic gaps up
to $0.17$ at near-identical accuracy; \textbf{(2)} models with matched Pass@1
diverge substantially in sampling behavior, with Pass@4 gaps up to $10$ percentage points;
\textbf{(3)} RPC and PSF are weakly linearly associated in the analyzed subset, suggesting complementary descriptive information about reasoning
consistency and sampling trajectory; and \textbf{(4)} both forms of structure are
domain-conditional-a model's behavior shape changes across reasoning domains,
most strongly in the structural organization of its reasoning.

\paragraph{Contributions.}
\begin{itemize}
  \item We introduce \textbf{RPC}, a three-axis measure of reasoning-path
  consistency across repeated attempts, with its semantic axis assessed against
  human judgment.
  \item We introduce \textbf{PSF}, a three-parameter fingerprint of a model's
  Pass@$k$ scaling behavior that fits empirical sampling curves with high
  fidelity.
  \item We show that both instruments reveal large behavioral differences between
  models that Pass@1 reports as equivalent, and that their approach-rate and consistency measures show weak observed linear association, together providing a more complete picture of model behavior than
  accuracy alone.
    \item We release \textbf{Reasoning Fingerprints}, a dataset of 14{,}536
  reasoning attempts (16 models, three benchmarks, four attempts per problem)
  with traces, answers, correctness labels, and cost (Section~\ref{sec:dataset}).
\end{itemize}

\section{Related Work}

\paragraph{Beyond single-number evaluation.}
A growing body of work argues that benchmark accuracy alone is an inadequate
summary of model capability. Holistic evaluation efforts broaden the set of
reported metrics across many scenarios~\citep{https://doi.org/10.1111/nyas.15007, li_taxonomy_2026}, and analyses of
benchmark contamination, saturation, and construct validity have questioned what
leaderboard accuracy actually measures~\citep{NEURIPS2025_MeasuringwhatMatters, akhtar2026aibenchmarksplateausystematic, sander_detecting_2025}.
Human-evaluation rankings can also vary with annotator disagreement, which
disagreement-aware aggregation seeks to address~\citep{bonagiri2026stableval}.
Domain-specific evaluation includes harmful-content moderation, where few-shot
LLMs have been compared with existing baselines using text and visual inputs~\citep{bonagiri2025safer}.
This work
shares that motivation but takes a different cut: rather than adding more
scenarios or more accuracy-like metrics, we characterize the \emph{behavioral
shape} behind a fixed accuracy-how consistently a model reasons and how its
accuracy scales with sampling-and show that this shape varies sharply among
models that accuracy reports as equivalent.

\paragraph{Self-consistency and repeated sampling.}
Repeated sampling is central to modern inference. Self-consistency improves
reasoning accuracy by sampling multiple chains and marginalizing over reasoning paths to a majority answer~\citep{wang2023selfconsistencyimproveschainthought, zhou2025theoreticalstudybridginginternal, feng_optimal_2025}%
,and broader analyses
of repeated sampling show that Pass@$k$ can scale substantially with the number of
samples~\citep{qi2025learningreasonparallelsamples, 2024largelanguagemonkeys}. These methods treat the multiple
samples as a means to a better \emph{answer}; we instead treat them as a window
into model \emph{behavior}. RPC measures whether the sampled reasoning paths are
mutually consistent, and PSF measures the rate at which additional samples convert
into additional correct answers-two properties of the sampling process itself,
orthogonal to its use as an accuracy-boosting technique.

\paragraph{Pass@$k$ and scaling behavior.}
Pass@$k$ is widely reported, particularly in code
generation~\citep{tang2024biocoderbenchmarkbioinformaticscode, chen2021evaluatinglargelanguagemodels, kulal2019spocsearchbasedpseudocodecode, chen_hardsecbench_2026}, and recent work characterizes how performance
scales with inference-time compute and repeated
attempts~\citep{chen2025provablescalinglawstesttime, 2024largelanguagemonkeys, thrampoulidis2026advantageshapingsurrogatereward, levi_simple_2024}. These analyses
typically report Pass@$k$ at a few fixed $k$ or study aggregate scaling trends.
PSF instead fits a compact parametric form to each model-benchmark Pass@$k$ curve,
yielding interpretable parameters-first-attempt accuracy, fitted asymptote,
and approach rate-that serve as a per-model fingerprint and make two models'
sampling behavior directly comparable even when their Pass@1 is identical.

\paragraph{Reasoning-path and consistency analysis.}
Several lines of work examine the internal structure of model
reasoning-faithfulness of chain-of-thought to the final
answer~\citep{shen2026faithcotbenchbenchmarkinginstancelevelfaithfulness, paul-etal-2024-making, NEURIPS2025_MeasuringFaithfulness}, the effect of reasoning-chain
perturbations, and stability of outputs under paraphrase or resampling. Causal
intervention on agent traces has also been used to locate failure-inducing steps
and construct minimal counterfactual repairs~\citep{bonagiri2026causalflow}. Work on
output consistency typically asks whether a model produces the same \emph{answer}
under perturbation. RPC asks a finer question: whether the model traverses the
same \emph{path} to its answers across attempts, decomposed into lexical,
structural, and semantic similarity. To our knowledge, reasoning-path consistency
across repeated attempts has not previously been formalized as a multi-axis,
human-assessed metric and used to distinguish models at matched accuracy.

\paragraph{Model fingerprinting and behavioral comparison.}
Prior work has sought to identify or distinguish models from their
outputs-stylometric and watermark-based fingerprinting, and behavioral
comparison of model families~\citep{pasquini2025llmmapfingerprintinglargelanguage}. RPC and PSF can be read as behavioral fingerprints,
but our goal is not identification: it is measurement of behavioral
\emph{dimensions}-reasoning consistency and sampling trajectory-that are
interpretable and intended as complementary descriptions of repeated-sampling
behavior.

\section{Experimental Setup}
\label{sec:setup}

Both instruments operate on the same underlying data-a set of repeated model
attempts at each problem-which we describe here. For each model and benchmark,
every problem is attempted $k=4$ times under
independent sampling~\citep{wang2023selfconsistencyimproveschainthought}, yielding four full responses per problem. Each response
contains the model's reasoning text and its final answer, and is graded against
the benchmark's gold answer to produce a per-attempt correctness label. RPC
operates on the four reasoning texts; PSF operates on the four correctness
labels.

\paragraph{Models and benchmarks.}
We evaluate sixteen models spanning seven developers (Anthropic, Google, OpenAI,
DeepSeek, xAI, MiniMax, and Qwen) across four reasoning benchmarks: law (AGIEval
LSAT-AR)~\citep{zhong2023agievalhumancentricbenchmarkevaluating}, mathematics (AIME 2025)~\citep{aime25}, graduate-level science (GPQA Diamond)~\citep{rein2023gpqagraduatelevelgoogleproofqa}, and
multimodal reasoning (MMMU subsets)~\citep{yue2024mmmumassivemultidisciplinemultimodal}. Benchmarks, the full model roster, and
per-benchmark coverage are detailed in Appendix~\ref{app:models}
(Tables~\ref{app:tab:models} and~\ref{app:tab:coverage}).

\paragraph{The Reasoning Fingerprints dataset.}
\label{sec:dataset}
All analyses use a single set of repeated attempts: 4{,}428 model--problem
records and 17{,}692 attempts (Table~\ref{tab:dataset}). We release all of
them except GPQA Diamond, whose authors ask that the questions not be published
in plain text: 3{,}639 records and 14{,}536 attempts.\footnote{\url{https://huggingface.co/datasets/reasoning-fingerprints-anon/REASONING-FINGERPRINTS}}
Every attempt stores the prompt, the reasoning text
returned by the provider, the final answer, a correctness label, and token,
cost, and latency counts. PSF uses only the correctness labels; RPC uses the
reasoning text. Release details, schema, and license are in
Appendix~\ref{app:code-data}.

\begin{table}[t]
\centering
\small
\begin{tabular}{@{}lrrr@{}}
\toprule
\textbf{Benchmark} & \textbf{Models} & \textbf{Records} & \textbf{Attempts} \\
\midrule
AGIEval LSAT-AR  & 12 & 2{,}415 & 9{,}657 \\
AIME 2025        & 16 &    418  & 1{,}655 \\
GPQA Diamond$^\dagger$ &  4 &    789  & 3{,}156 \\
MMMU (3 subsets) &  9 &    806  & 3{,}224 \\
\midrule
\textbf{Total}   & 16 & 4{,}428 & 17{,}692 \\
Released         & 16 & 3{,}639 & 14{,}536 \\
\bottomrule
\end{tabular}
\caption{The Reasoning Fingerprints dataset. A record is one model--problem
pair with up to four attempts. $^\dagger$Used in all analyses but not
publicly released (Appendix~\ref{app:code-data}).}
\label{tab:dataset}
\end{table}

\paragraph{Reasoning-text availability and representation.}
\label{sec:cot-exclusion}
RPC requires access to a model's reasoning text, not only its final answer~\citep{zhang_steal_2026, twist_collapse_2026}.
The form of this reasoning text varies by provider. Open-weight models, including GPT-OSS-120B, return raw reasoning traces, while the OpenAI o-series, GPT-5 models, and Gemini models return provider-written reasoning summaries. We compute RPC using the reasoning text returned by the provider when available. Therefore, OpenAI-family models with available reasoning summaries are included in RPC analyses. However, raw reasoning traces and provider-written summaries are not equivalent representations, which we treat as a limitation when comparing RPC across providers. PSF does not depend on reasoning-text availability, as it is computed from per-attempt correctness labels rather than reasoning texts. This asymmetry is intrinsic to
what each instrument measures and we report each instrument over the set of models
for which it is defined (Table~\ref{app:tab:models}).

\section{Metrics: RPC and PSF}
\label{sec:methods}

We introduce two instruments that operate on the same raw material-a model's
repeated attempts at a problem (Section~\ref{sec:setup})-but measure different
properties of its behavior. \textbf{Reasoning Path Consistency} (RPC;
Section~\ref{sec:rpc}) measures how similar a model's reasoning \emph{paths} are
across attempts. \textbf{Parametric Sampling Fingerprints} (PSF;
Section~\ref{sec:psf}) measures how a model's \emph{accuracy} scales as attempts
accumulate.

\subsection{Reasoning Path Consistency (RPC)}
\label{sec:rpc}

Given the set of reasoning traces $\{r_1, r_2, r_3, r_4\}$ a model produces on a
problem, RPC measures their mutual similarity, averaged over all
$\binom{4}{2}=6$ pairs. We measure similarity along three complementary axes.

\paragraph{\textsc{RPC-L} (lexical).}
For each pair of traces, we compute the overlap of their word $n$-grams
($n=3$)~\citep{papineni-etal-2002-bleu}, capturing surface-level reuse of phrasing.  We utilize the Jaccard Similarity Index~\citep{travieso2024analyticalapproachjaccardsimilarity} to normalize the RPC-L values to be from 0 to 1 since the traces in each sample are of varying lengths. \textsc{RPC-L} is reported as the normalized pairwise $n$-gram overlap across the six trace pairs. 

\paragraph{\textsc{RPC-S} (structural).}
Each trace is abstracted to its sequence of step types (define, calculate, verify,
conclude), and \textsc{RPC-S} measures the similarity of these step-type
sequences across attempts~\citep{hong-etal-2025-slim, lee-hockenmaier-2025-evaluating}. It captures whether the model organizes its solution
in the same way across attempts, independent of the specific content.

\paragraph{\textsc{RPC-Sem} (semantic, early approach).}
Each trace is embedded with a sentence-embedding model
(\texttt{all-MiniLM-L6-v2})~\citep{reimers2019sentencebertsentenceembeddingsusing, wang2020minilmdeepselfattentiondistillation}%
, and \textsc{RPC-Sem} is the mean pairwise cosine
similarity of the four embeddings. The encoder reads at most 256 word pieces, so
each embedding represents the opening of the attempt, where the model frames the
problem and sets out its approach. \textsc{RPC-Sem} therefore measures
\emph{early-approach similarity}: whether the model begins the problem in
semantically similar terms across attempts, independent of exact wording or step
structure. It does not measure similarity over the full trace. \textsc{RPC-Sem} is
our primary axis; as we show in
Section~\ref{sec:results-validation}, the axis with the largest observed association with human judgments
of reasoning similarity.

\paragraph{Validation.}
Because RPC is a new metric, we validate it against human judgment
(Appendix~\ref{app:rpc-details})~\citep{graham-baldwin-2014-testing, NEURIPS2025_MeasuringwhatMatters}. Annotators labeled whether two reasoning paths
take ``the same approach'' on a set of $50$ trace pairs, and we correlate these
judgments with each RPC axis. \textsc{RPC-Sem}
correlates with human judgment at Spearman $\rho = 0.34$ ($n=50$, $p=0.017$); the
lexical and structural axes capture related signal but are weaker proxies for
human similarity judgments at this scale, and we therefore treat \textsc{RPC-Sem}
as the primary axis with preliminary human-alignment evidence (Section~\ref{sec:results-validation}).
Human pair judgments are compared with four-attempt record averages, not the
exact displayed pair scores. The result is preliminary alignment evidence.
Appendix~\ref{app:rpc-details} gives full computation protocols, the strict-row
filter, and supplementary RPC breakdowns.

\subsection{Parametric Sampling Fingerprints (PSF)}
\label{sec:psf}

For a given model and benchmark, let $\text{Pass@}k$ denote the probability that
at least one of $k$ independent attempts is correct, estimated empirically for
$k = 1, \dots, 4$. PSF summarizes this curve with a three-parameter form:
\begin{equation}
  \text{Pass@}k = \alpha + (\beta - \alpha)\,\bigl(1 - e^{-\gamma (k-1)}\bigr),
  \label{eq:psf}
\end{equation}
which follows the same exponential-saturation form as~\citet{amer2026flopefficienttrainingearlystopping},
fit per model-benchmark pair by least squares~\citep{kazdan2025efficientpredictionpasskscaling, amer2026flopefficienttrainingearlystopping}.
Curve fits by benchmark are shown in Appendix~\ref{app:psf-details}
(Figures~\ref{fig:psf_fits}, \ref{fig:psf-aime}, \ref{fig:psf-gpqa}, and~\ref{fig:psf-mmmu}).

The parameters have direct
interpretations: $\alpha$ is first-attempt accuracy ($\text{Pass@}1$); $\beta$ is
the asymptote fitted from $k = 1 \dots 4$; and $\gamma > 0$ governs how
quickly the model approaches that ceiling-a large $\gamma$ indicates near-immediate
saturation (most of the benefit comes from the first additional sample), while a small
$\gamma$ indicates accuracy that continues to grow with more attempts. The triple
$(\alpha, \beta, \gamma)$ is a compact fingerprint of a model's sampling behavior
and renders two models' scaling directly comparable even when their $\alpha$ is
identical.

PSF describes observed Pass@1 through Pass@4 and is not used for extrapolation.
Its fitted asymptote is not an established attainable ceiling.

\paragraph{Fit quality and degenerate cases.}
Equation~\ref{eq:psf} fits the empirical curves well, but some model-benchmark
pairs are degenerate for curve-fitting: when accuracy barely changes across $k$
(so $\alpha \approx \beta$), when $\gamma$ is pushed to a boundary by the
optimizer, or when a benchmark has too few problems to estimate four Pass@$k$
points reliably~\citep{kazdan2025efficientpredictionpasskscaling}. We report fit quality both over all fits and over a
\emph{non-degenerate} subset (those with $|\alpha-\beta| > 0.02$, $\gamma$ away
from the optimizer boundary, and at least $30$ problems), and base interpretive
claims on the non-degenerate subset (Section~\ref{sec:results-psf}).
Appendix~\ref{app:psf-details} reports the fitting procedure, per-benchmark curve
fits (Figures~\ref{fig:psf_fits}, \ref{fig:psf-aime}, \ref{fig:psf-gpqa},
and~\ref{fig:psf-mmmu}), and the full parameter table for all model-benchmark pairs
(Tables~\ref{tab:psf-full-a} and~\ref{tab:psf-full-b}).

\subsection{Association Between the Two Instruments}
\label{sec:independence}

RPC and PSF are designed to measure different things-path consistency versus
accuracy scaling-and we verify empirically that they are not redundant. Joining
the two instruments on the model-benchmark pairs for which both are defined, we
find that the PSF approach-rate $\gamma$ is at most weakly correlated with all
three RPC axes (Section~\ref{sec:results-independence}). This comparison motivates reporting both, but does not establish independence
or exclude nonlinear association~\citep{di2025bestofmajorityminimaxoptimalstrategypassk, chang2023surveyevaluationlargelanguage}.

\section{Results}
\label{sec:results}

We organize results around the paper's thesis. We first validate RPC against
human judgment and characterize the relationship among its three axes
(Section~\ref{sec:results-validation}). We then present the two central
findings-that models matched on Pass@1 diverge under RPC
(Section~\ref{sec:results-rpc-div}) and under PSF
(Section~\ref{sec:results-psf})-describe their weak observed linear association (Section~\ref{sec:results-independence}), and show that behavioral
shape is domain-conditional (Section~\ref{sec:results-domain}).

\subsection{RPC Validation and Axis Structure}
\label{sec:results-validation}

\paragraph{RPC-Sem aligns with human judgment.}
On $50$ trace pairs labeled by humans for whether they take ``the same
approach'' (labeling protocol in Appendix~\ref{app:rpc-details}),
\textsc{RPC-Sem} correlates with human judgment at Spearman
$\rho = 0.34$ ($p = 0.017$; Table~\ref{tab:human-validation}), consistent with prior work validating semantic
similarity metrics against human annotations~\citep{zhang2020bertscoreevaluatingtextgeneration}. The lexical and
structural axes capture related signal but are weaker proxies for human
similarity judgments at this scale; we therefore treat \textsc{RPC-Sem} as the
primary axis throughout. The $p$-values are unadjusted; a Bonferroni correction
for three Spearman tests gives approximately $0.051$. Differences in significance
do not establish differences between correlations.

\begin{table}[H]
\centering
\small
\begin{tabular}{lcccc}
\toprule
\textbf{Human vs} & \textbf{$r$} & \textbf{$p_r$} & \textbf{$\rho$} & \textbf{$p_\rho$} \\
\midrule
\textsc{RPC-Sem} & 0.34    & 0.015 & 0.34 & 0.017 \\
\textsc{RPC-S}   & 0.12    & 0.40  & 0.10 & 0.49 \\
\textsc{RPC-L}   & $-0.09$ & 0.56  & 0.14 & 0.33 \\
\bottomrule
\end{tabular}
\caption{Correlation between human ``same approach'' judgments and each RPC axis ($n = 50$ labeled trace pairs; $r$ = Pearson, $\rho$ = Spearman, with their $p$-values). Reported $p$-values are unadjusted.}
\label{tab:human-validation}
\end{table}

\paragraph{The three axes are correlated but distinct.}
Table~\ref{tab:metric-metric} reports the pairwise correlations among the three
RPC axes over strict model-question cells. The axes rise together-lexical,
structural, and semantic consistency are positively correlated-but no pair
approaches $\rho = 1$. Vocabulary, organization, and meaning are related but
separable signals, not three names for the same quantity, which justifies
reporting all three rather than collapsing them (strict-row definition in
Appendix~\ref{app:rpc-details}), in line with broader evidence that generation-quality
and accuracy metrics can vary independently~\citep{chang2023surveyevaluationlargelanguage}.

\begin{table}[H]
\centering
\small
\begin{tabular}{lcc}
\toprule
\textbf{Axis pair} & \textbf{Spearman $\rho$} & \textbf{Pearson $r$} \\
\midrule
\textsc{RPC-L} vs \textsc{RPC-Sem}  & 0.70 & 0.56 \\
\textsc{RPC-L} vs \textsc{RPC-S}    & 0.39 & 0.35 \\
\textsc{RPC-S} vs \textsc{RPC-Sem}  & 0.25 & 0.24 \\
\bottomrule
\end{tabular}
\caption{Pairwise correlations among the three RPC axes over $n = 3{,}998$ strict
model-question cells (all three axes defined; all $p < 10^{-50}$). The axes are
positively correlated but far from identical.}
\label{tab:metric-metric}
\end{table}

\subsection{Models Matched on Pass@1 Diverge in Reasoning Consistency}
\label{sec:results-rpc-div}

Our first central finding is that first-attempt accuracy does not determine
reasoning-path consistency. For every benchmark we identify model pairs whose
Pass@1 differs by at most $0.02$ and compare their per-question \textsc{RPC-Sem}
distributions. Across all models, $42$ such matched pairs qualify on the law
benchmark (Table~\ref{tab:matched-pass1-rpc}), and they exhibit substantial
\textsc{RPC-Sem} gaps despite near-identical accuracy: $21$ of $42$ pairs differ
by at least $0.05$ in mean \textsc{RPC-Sem}, $12$ by at least $0.10$, and $3$ by
at least $0.15$.

\begin{table}[htbp] 
\centering
\footnotesize 
\setlength{\tabcolsep}{3pt} 
\begin{tabular}{llcc}
\toprule
\textbf{Model A} & \textbf{Model B} & \textbf{\shortstack{Pass@1\\gap}} & \textbf{\shortstack{RPC-Sem\\gap}} \\
\midrule
Claude-4.5-Sonnet & Gemini-2.5-Pro  & 0.004 & 0.168 \\
Claude-4.5-Sonnet & GPT-5.1         & 0.002 & 0.157 \\
Claude-4-Opus     & Gemini-2.5-Pro  & 0.009 & 0.155 \\
Claude-4-Opus     & GPT-5.1         & 0.015 & 0.144 \\
Claude-4.5-Sonnet & GPT-5           & 0.001 & 0.126 \\
\bottomrule
\end{tabular}
\caption{Matched-Pass@1 pairs with the largest \textsc{RPC-Sem} gaps on AGIEval LSAT-AR ($|\Delta\text{Pass@1}| \le 0.02$; all models; $n = 42$ qualifying pairs). Among these 42 pairs, 21 differ by $\ge 0.05$, 12 by $\ge 0.10$, and 3 by $\ge 0.15$ in mean \textsc{RPC-Sem}; Mann-Whitney tests on per-question \textsc{RPC-Sem} reject equality at $p < 10^{-50}$ for all rows shown.}
\label{tab:matched-pass1-rpc}
\end{table}

The clearest example is Claude-4.5-Sonnet and Gemini-2.5-Pro: their Pass@1
differs by $0.004$-similar in observed accuracy-yet their mean
\textsc{RPC-Sem} differs by $0.168$, and a Mann-Whitney test on their
per-question \textsc{RPC-Sem} distributions rejects equality at
$p = 8 \times 10^{-76}$ (Table~\ref{tab:matched-pass1-rpc}). Gemini reaches the
same first-attempt accuracy as Claude while taking markedly less consistent
reasoning paths across attempts. Two models that a leaderboard reports as
equivalent are, in their reasoning behavior, not equivalent at all~\citep{li_beyond_2026}.

\subsection{Models Matched on Pass@1 Diverge in Sampling Behavior}
\label{sec:results-psf}

Our second central finding is the PSF analogue: first-attempt accuracy does not
determine how accuracy scales with more attempts.

\paragraph{PSF fits the data well.}
Across $41$ model-benchmark pairs, Equation~\ref{eq:psf} achieves a mean
$R^2$ of $0.96$. Restricting to the $22$ non-degenerate fits (Section~\ref{sec:psf})
the mean $R^2$ is $0.96$ and \emph{every} fit exceeds $0.90$
(Figures~\ref{fig:psf_fits}, \ref{fig:psf-aime}, \ref{fig:psf-gpqa}, and~\ref{fig:psf-mmmu}
in Appendix~\ref{app:psf-details}), describing close in-sample fit to four dependent points, rather than
out-of-sample validity or parameter precision (full fits in
Appendix~\ref{app:psf-details}, Tables~\ref{tab:psf-full-a}
and~\ref{tab:psf-full-b}).

\paragraph{Matched Pass@1, divergent Pass@4.}
Among model pairs matched on Pass@1 (within $0.02$), the clearest example is
GPT-OSS-120B and GPT-5-mini on mathematics: their Pass@1 differs by $0.006$, but
their Pass@4 differs by $0.105$-more than ten percentage points. GPT-OSS-120B's fitted
approach-rate $\gamma$ hits the optimizer bound (Table~\ref{tab:psf-matched-pair})
and is poorly identified; its numerical ratio to GPT-5-mini's is not interpretable. GPT-OSS-120B saturates almost
immediately at a lower ceiling, while GPT-5-mini continues to convert additional
samples into additional correct answers. A practitioner choosing between them on
Pass@1 alone would see no difference; under repeated sampling, one is
substantially more useful than the other. Large Pass@4 gaps at matched Pass@1 are
concentrated rather than ubiquitous (Figure~\ref{fig:psf-gap-dist} in
Appendix~\ref{app:psf-details})-one pair exceeds a ten-point gap in the
strict matched set-but the existence of such pairs demonstrates that Pass@1 and
sampling trajectory are decoupled.

\begin{table}[H]
\centering
\small
\begin{tabular}{lcccc}
\toprule
\textbf{Model} & $\boldsymbol{\alpha}$ & $\boldsymbol{\beta}$ & $\boldsymbol{\gamma}$ & $\boldsymbol{R^2}$ \\
\midrule
GPT-OSS-120B & 0.828 & 0.862 & $30.0^{\dagger}$ & 1.000 \\
GPT-5-mini   & 0.833 & 0.958 & 1.358             & 0.956 \\
\bottomrule
\end{tabular}
\caption{PSF parameters for the matched-Pass@1 pair on AIME~2025 with the largest
sampling divergence. The two models differ by $\Delta\alpha = 0.005$ but by
$\Delta\beta = 0.096$ in fitted asymptote with an empirical Pass@4 gap of~0.105; the boundary-hitting approach rate is
poorly identified.
$^{\dagger}$GPT-OSS-120B's $\gamma$ hit the optimizer upper bound,
describing a rapid observed plateau without establishing a lower confidence limit.}
\label{tab:psf-matched-pair}
\end{table}

\subsection{Weak Observed Linear Association}
\label{sec:results-independence}

If RPC and PSF measured the same underlying property, reporting both would be
redundant. They do not. Joining the two instruments on the model-benchmark pairs
for which both are defined, the PSF approach-rate $\gamma$ is at most weakly
correlated with each RPC axis (absolute Pearson $r \le 0.13$ across axes;
Figure~\ref{fig:independence-scatter} in Appendix~\ref{app:psf-details}). Reasoning-path consistency and sampling
trajectory are thus distinct dimensions of behavior: a model can be highly
consistent yet saturate quickly, or inconsistent yet keep improving with samples.
This weak observed linear association suggests complementary descriptive
information; it does not establish statistical independence. The $22$ cells also
reuse models across benchmarks, limiting inference.

\subsection{Behavioral Shape Is Domain-Conditional}
\label{sec:results-domain}

Finally, a model's behavioral shape is not fixed-it varies across reasoning
domains, and the two RPC axes localize \emph{where} it varies.
Figure~\ref{fig:rpc-sem-heatmap} in Appendix~\ref{app:rpc-details} shows that semantic consistency
(\textsc{RPC-Sem}) shifts by benchmark for the same model: a model can score high
on law and lower on math or GPQA. By contrast, Figure~\ref{fig:rpc-s-heatmap} in
Appendix~\ref{app:rpc-details} shows that structural consistency (\textsc{RPC-S}) varies more sharply across
domains-mean within-model range $0.10$ (max $0.25$ for Gemini-3)-whereas
\textsc{RPC-Sem} is comparatively stable (mean within-model range $0.056$; max
$0.091$). Table~\ref{tab:rpc-reasoning-mode} further shows that designated
reasoning models pool slightly higher mean \textsc{RPC-Sem} and \textsc{RPC-S}
than non-reasoning models on strict rows, though this comparison is descriptive
only. In other words, models tend to preserve the \emph{meaning}-level consistency
of their reasoning across domains while varying the \emph{structural} organization
of that reasoning by domain. Lexical consistency profiles and mean
\textsc{RPC-Sem} by provider family on the law benchmark appear in
Appendix~\ref{app:rpc-details} (Figure~\ref{fig:rpc-l-heatmap}; Table~\ref{tab:rpc-family-lsat}). This contrast both reinforces that the axes
measure distinct properties and gives a concrete account of how reasoning behavior
adapts to task type.

\begin{table}[htbp] 
\centering
\footnotesize 
\setlength{\tabcolsep}{4.5pt} 
\begin{tabular}{lcccc}
\toprule
\textbf{Mode} & \textbf{\shortstack{Mean\\\textsc{RPC-Sem}}} & \textbf{\shortstack{Mean\\\textsc{RPC-S}}} & \textbf{\shortstack{Mean\\\textsc{RPC-L}}} & \textbf{$n$} \\
\midrule
Non-reasoning & 0.830 & 0.544 & 0.055 & 3{,}149 \\
Reasoning     & 0.851 & 0.594 & 0.081 & 849 \\
\bottomrule
\end{tabular}
\caption{Pooled RPC by reasoning mode on strict rows. ``Reasoning'' denotes the models designated as dedicated reasoning models in our analysis code (o4-mini and DeepSeek-R1); all other models are pooled as non-reasoning. Descriptive only.}
\label{tab:rpc-reasoning-mode}
\end{table}

\subsection{Small Pooled Association with Cost Variance}
\label{sec:results-null}

We also tested whether reasoning-path consistency predicts the stability of
per-attempt cost, hypothesizing that more consistent reasoning would yield more
predictable compute. Table~\ref{tab:rpc-cost-var} reports pooled correlations
between per-question cost variance (across four attempts) and each RPC axis over
$n = 3{,}998$ strict rows. The observed correlation
between \textsc{RPC-Sem} and cost variance is small (Pearson $r = 0.098$;
bootstrap 95\% CI $[0.077, 0.129]$) and in the opposite direction to the
hypothesis. This does not support the hypothesized negative association, but it does not
establish absence of association (strict-row pool defined in
Appendix~\ref{app:rpc-details}).

\begin{table}[H]
\centering
\small
\begin{tabular}{lcc}
\toprule
\textbf{Comparison} & \textbf{Pearson $r$} & \textbf{Spearman $\rho$} \\
\midrule
Cost var.\ vs \textsc{RPC-Sem} & 0.098 & 0.113 \\
Cost var.\ vs \textsc{RPC-S}   & 0.011 & $-$0.136 \\
Cost var.\ vs \textsc{RPC-L}   & $-$0.016 & $-$0.062 \\
\bottomrule
\end{tabular}
\caption{Correlation between per-question cost variance (across four attempts) and RPC metrics ($n = 3{,}998$ strict rows). Bootstrap 95\% CI for Pearson $r$ (\textsc{RPC-Sem} vs cost var.): [0.077, 0.129] (500 resamples).}
\label{tab:rpc-cost-var}
\end{table}
\section{Discussion}
\label{sec:discussion}

\paragraph{Capability has a shape.}
The recurring pattern across our results is that two models can be
indistinguishable on Pass@1 and yet behave differently in ways that matter. They
can reason along more or less consistent paths (RPC) \citep{chen-etal-2024-self-para, wan-etal-2025-reasoning}, and they can convert
additional attempts into additional correct answers at very different rates (PSF) \citep{aggarwal-etal-2023-lets}.
Neither property is visible in first-attempt accuracy, and-because the two
instruments are weakly linearly associated in the analyzed subset-neither is reducible to the other.
A single accuracy number projects a multidimensional behavior onto one axis;
RPC and PSF recover two of the dimensions it discards \citep{liu-etal-2024-self-contradictory}.

\paragraph{Practical implications.}
The two instruments speak to different deployment decisions. PSF is directly
actionable for inference-time sampling: a model with a low approach-rate $\gamma$
and a high ceiling $\beta$ shows gains across the sampled range ($k \le 4$)
\citep{gui-etal-2024-bonbon, sun-etal-2024-fast-best-of-n}, while a model that saturates
immediately does not, and two models tied on Pass@1 can sit on opposite sides of
this divide~\citep{2024largelanguagemonkeys}. Choosing a model for a best-of-$k$ pipeline on Pass@1 alone can
therefore overlook sampling gains. Realizing oracle Pass@$k$ requires an
answer-selection mechanism; it is not verifier-selected or majority-vote accuracy. RPC may inform descriptive comparisons relevant to auditing:
auditability and debugging benefits are not evaluated here. Low consistency at
high accuracy suggests the model
reaches correct answers by variable routes-relevant where the reasoning, not
just the answer, is subject to review~\citep{pinhanez2025nondeterminismsmallllmsevidence, zeng-etal-2026-harnessing, NEURIPS2025_MeasuringFaithfulness, weng-etal-2023-large, hong-etal-2024-closer}.

\paragraph{Semantic stability, structural variation.}
The domain analysis offers a more specific behavioral observation: across
reasoning domains, models tend to hold their \emph{semantic} reasoning consistency
roughly fixed while varying the \emph{structural} organization of their reasoning.
A plausible reading is that models adapt the scaffolding of a solution to the
demands of a domain-more verification steps here, more calculation steps there-while
keeping the underlying conceptual approach comparatively stable~\citep{wen_scaffolding_2025, nair-wang-2024-midgard, wang-etal-2026-chain}. That semantic and
structural consistency dissociate in this way is further evidence that the RPC
axes are not interchangeable.

\paragraph{What the instruments do not claim.}
RPC and PSF measure properties of behavior, not its quality \citep{huang-etal-2024-uncertainty, cruz-etal-2024-risk-scores}. High consistency is
not inherently good: a model can be consistently wrong~\citep{patwardhan2024automatedconsistencyanalysisllms}.
A high approach rate is not inherently good either, since it may reflect a low ceiling reached quickly. The
instruments are descriptive: they expose structure that accuracy hides, and leave
the normative question of which shape is preferable to the deploying practitioner,
whose answer will depend on whether they value single-shot accuracy, best-of-$k$
performance, auditability, or cost. The contribution is that this structure is now
measurable and comparable across models, rather than collapsed into a number.

\paragraph{Toward shape-aware evaluation.}
Taken together, the results argue for reporting model behavior as more than a point
on a leaderboard. A model card that listed, alongside accuracy, a model's sampling
fingerprint $(\alpha, \beta, \gamma)$ and its reasoning-consistency profile would
convey decision-relevant information that accuracy alone omits~\citep{Mitchell_2019, zhang-etal-2025-reasonerrank}. We do not claim
RPC and PSF are the only such dimensions, or the most important ones; we claim that
behavioral shape is real, measurable, independent of accuracy, and worth reporting.

\section{Conclusion}
\label{sec:conclusion}

We argued that Pass@1 accuracy is a lossy summary of a reasoning model's behavior,
and we introduced two instruments that recover structure it discards. Reasoning
Path Consistency (RPC) measures how similar a model's reasoning paths are across
repeated attempts, along lexical, structural, and semantic axes, with its semantic
axis assessed against human judgments of reasoning similarity. Parametric Sampling
Fingerprints (PSF) summarize how a model's accuracy scales with additional attempts
through a compact three-parameter curve that fits empirical Pass@$k$ behavior with
high fidelity. Across sixteen models and four reasoning benchmarks, both instruments revealed
large behavioral differences between models that Pass@1 reports as equivalent:
models tied on first-attempt accuracy diverge by up to $0.17$ in semantic reasoning
consistency and by up to ten percentage points in Pass@4. The two instruments are
weakly linearly associated in the analyzed subset, capturing distinct dimensions of behavior, and both
dimensions are domain-conditional-most visibly, models preserve semantic
consistency across domains while varying their structural organization. Capability,
in short, is not a scalar: it has a shape that accuracy alone cannot express. RPC requires accessible reasoning text, and provider representations differ.
The strongest matched-accuracy comparisons are limited to particular benchmarks.
Further work should expand blinded human assessment, paired comparisons, and
uncertainty analysis. We release the Reasoning Fingerprints dataset and code
(Appendix~\ref{app:code-data}); Appendices~\ref{app:models}--\ref{app:psf-details}
describe the roster and computations.

\section*{Limitations}
\label{sec:limitations}

\paragraph{Reasoning-text representation varies across providers.} RPC requires
provider-returned reasoning text, but the form of this text differs across models.
Open-weight models, including GPT-OSS-120B, return raw reasoning traces, while the
OpenAI o-series, GPT-5 models, and Gemini models return provider-written reasoning
summaries. RPC therefore measures consistency in the reasoning representation made
available by each provider, and cross-provider comparisons should be interpreted
with this distinction in mind.

\paragraph{Scope of the matched-accuracy analysis.} The matched-Pass@1 analysis of
reasoning consistency is reported on the law benchmark, where most matched pairs
qualify ($42$, against $13$ on AIME and $14$ across the MMMU subsets), and the
largest PSF Pass@4 gaps are concentrated in a few pairs rather than pervasive.
The findings establish that Pass@1 can decouple from reasoning consistency and from
sampling trajectory, not that it does so uniformly across all models and tasks.

\paragraph{Human validation scale and independence.} RPC-Sem is assessed against
$50$ human ``same-approach'' judgments, provided by student researchers affiliated
with the project rather than by independent annotators. Annotator familiarity with
the project could bias judgments toward the metric, and $50$ pairs give limited
precision ($\rho = 0.34$, 95\% CI $[0.06, 0.56]$). The lexical and structural axes
are weaker proxies for human judgment at this scale. A larger study with
independent, blinded annotators would be needed to characterize all three axes and
to estimate agreement more precisely~\citep{artstein-poesio-2008-survey}.

\paragraph{RPC-Sem covers the opening of each trace.} Because the sentence encoder
truncates its input at 256 word pieces, \textsc{RPC-Sem} reflects the early part of
each attempt, where the approach is set out, and not later stages such as
verification, backtracking, or the final derivation. Attempts that begin the same
way but diverge later score as similar. Because the window has a fixed length, it
covers a larger share of short traces than of long ones, so cross-model
differences in \textsc{RPC-Sem} are differences in early-approach similarity at
different trace coverage. The complete-trace human judgments in Section~\ref{sec:results-validation}
provide only indirect evidence for this prefix-based definition.

\paragraph{Four attempts.} Both instruments are computed from $k=4$ attempts per
problem. RPC consistency is averaged over six trace pairs, and PSF curves are fit to
four Pass@$k$ points; more attempts would yield more stable consistency estimates and
better-constrained curve fits, and might reveal scaling behavior beyond $k=4$ that a
four-point fit cannot capture.

\paragraph{Metric design choices.} Each RPC axis embeds specific choices-$n$-gram
order for the lexical axis, the step-type abstraction for the structural axis, and
the sentence-embedding model for the semantic axis (Appendix~\ref{app:rpc-details})
and the PSF form assumes a particular three-parameter functional shape
(Appendix~\ref{app:psf-details}). Alternative choices, including how much of each
trace an axis reads, could yield different absolute values and different gap sizes
between matched models.

\paragraph{Potential risks.} Our instruments (RPC and PSF) are descriptive measures
of model behavior and do not generate content or take actions, so the direct risks
are limited. The principal risk is misinterpretation: RPC and PSF measure the
\emph{shape} of model behavior, not its quality, and treating a high-consistency
or fast-saturating fingerprint as evidence of a ``better'' model would be a
misuse-a model can be consistently wrong or saturate quickly at a low ceiling
(Section~\ref{sec:discussion}). If shape-aware metrics were adopted in model
reporting, they should complement rather than replace accuracy and task-grounded
evaluation. All evaluation uses public benchmarks and model outputs and involves
no personal or sensitive data; our human-validation study collected only
similarity judgments over reasoning traces.

\bibliography{custom}

@inproceedings{hong-etal-2025-slim,
    title = "Slim-{SC}: Thought Pruning for Efficient Scaling with Self-Consistency",
    author = "Hong, Colin  and
      Guo, Xu  and
      Singh, Anand Chaanan  and
      Choukse, Esha  and
      Ustiugov, Dmitrii",
    editor = "Christodoulopoulos, Christos  and
      Chakraborty, Tanmoy  and
      Rose, Carolyn  and
      Peng, Violet",
    booktitle = "Proceedings of the 2025 Conference on Empirical Methods in Natural Language Processing",
    month = nov,
    year = "2025",
    address = "Suzhou, China",
    publisher = "Association for Computational Linguistics",
    url = "https://aclanthology.org/2025.emnlp-main.1750/",
    doi = "10.18653/v1/2025.emnlp-main.1750",
    pages = "34500--34517",
    ISBN = "979-8-89176-332-6"
}

@inproceedings{lee-hockenmaier-2025-evaluating,
    title = "Evaluating Step-by-step Reasoning Traces: A Survey",
    author = "Lee, Jinu  and
      Hockenmaier, Julia",
    editor = "Christodoulopoulos, Christos  and
      Chakraborty, Tanmoy  and
      Rose, Carolyn  and
      Peng, Violet",
    booktitle = "Findings of the Association for Computational Linguistics: EMNLP 2025",
    month = nov,
    year = "2025",
    address = "Suzhou, China",
    publisher = "Association for Computational Linguistics",
    url = "https://aclanthology.org/2025.findings-emnlp.94/",
    doi = "10.18653/v1/2025.findings-emnlp.94",
    pages = "1789--1814",
    ISBN = "979-8-89176-335-7"
}

@inproceedings{NEURIPS2025_MeasuringwhatMatters,
 author = {Bean, Andrew M. and Kearns, Ryan Othniel and Romanou, Angelika and Hafner, Franziska Sofia and Mayne, Harry and Batzner, Jan and Foroutan Eghlidi, Negar and Schmitz, Chris and Korgul, Karolina and Batra, Hunar and Deb, Oishi and Beharry, Emma and Emde, Cornelius and Foster, Thomas and Gausen, Anna and Grandury, Mar\'{\i}a and Han, Sophia and Hofmann, Valentin and Ibrahim, Lujain and Kim, Hazel and Kirk, Hannah Rose and Lin, Fangru and Liu, Gabrielle and Luettgau, Lennart and Magomere, Jabez and Rystr\o m, Jonathan and Sotnikova, Anna and Yang, Yushi and Zhao, Yilun and Bibi, Adel and Bosselut, Antoine and Clark, Ronald and Cohan, Arman and Foerster, Jakob and Gal, Yarin and Hale, Scott and Raji, Deborah and Summerfield, Christopher and Torr, Philip and Ududec, Cozmin and Rocher, Luc and Mahdi, Adam},
 booktitle = {Advances in Neural Information Processing Systems},
 doi = {10.52202/085713-0590},
 editor = {D. Belgrave and C. Zhang and H. Lin and R. Pascanu and P. Koniusz and M. Ghassemi and N. Chen},
 pages = {},
 publisher = {Curran Associates, Inc.},
 title = {Measuring what Matters: Construct Validity in Large Language Model Benchmarks},
 url = {https://proceedings.neurips.cc/paper_files/paper/2025/file/1967e0fc3aa6cbbace562f5cb8e3954e-Paper-Datasets_and_Benchmarks_Track.pdf},
 volume = {38, Main Conference},
 year = {2025}
}

@misc{di2025bestofmajorityminimaxoptimalstrategypassk,
      title={Best-of-Majority: Minimax-Optimal Strategy for Pass@$k$ Inference Scaling}, 
      author={Qiwei Di and Kaixuan Ji and Xuheng Li and Heyang Zhao and Quanquan Gu},
      year={2025},
      eprint={2510.03199},
      archivePrefix={arXiv},
      primaryClass={cs.LG},
      url={https://arxiv.org/abs/2510.03199}, 
}

@misc{amer2026flopefficienttrainingearlystopping,
      title={FLOP-Efficient Training: Early Stopping Based on Test-Time Compute Awareness}, 
      author={Hossam Amer and Maryam Dialameh and Hossein Rajabzadeh and Walid Ahmed and Weiwei Zhang and Yang Liu},
      year={2026},
      eprint={2601.01332},
      archivePrefix={arXiv},
      primaryClass={cs.CL},
      url={https://arxiv.org/abs/2601.01332}, 
}

@misc{kazdan2025efficientpredictionpasskscaling,
      title={Efficient Prediction of Pass@k Scaling in Large Language Models}, 
      author={Joshua Kazdan and Colin Sullivan and Rylan Schaeffer and Youssef Allouah and Kyssen Yu and Noam Levi and Sanmi Koyejo},
      year={2025},
      eprint={2510.05197},
      archivePrefix={arXiv},
      primaryClass={cs.AI},
      url={https://arxiv.org/abs/2510.05197}, 
}

@article{https://doi.org/10.1111/nyas.15007,
author = {Bommasani, Rishi and Liang, Percy and Lee, Tony},
title = {Holistic Evaluation of Language Models},
journal = {Annals of the New York Academy of Sciences},
volume = {1525},
number = {1},
pages = {140-146},
doi = {https://doi.org/10.1111/nyas.15007},
url = {https://nyaspubs.onlinelibrary.wiley.com/doi/abs/10.1111/nyas.15007},
eprint = {https://nyaspubs.onlinelibrary.wiley.com/doi/pdf/10.1111/nyas.15007},
year = {2023}
}

@misc{zhou2025theoreticalstudybridginginternal,
      title={A Theoretical Study on Bridging Internal Probability and Self-Consistency for LLM Reasoning}, 
      author={Zhi Zhou and Yuhao Tan and Zenan Li and Yuan Yao and Lan-Zhe Guo and Yu-Feng Li and Xiaoxing Ma},
      year={2025},
      eprint={2510.15444},
      archivePrefix={arXiv},
      primaryClass={cs.LG},
      url={https://arxiv.org/abs/2510.15444}, 
}

@misc{qi2025learningreasonparallelsamples,
      title={Learning to Reason Across Parallel Samples for LLM Reasoning}, 
      author={Jianing Qi and Xi Ye and Hao Tang and Zhigang Zhu and Eunsol Choi},
      year={2025},
      eprint={2506.09014},
      archivePrefix={arXiv},
      primaryClass={cs.CL},
      url={https://arxiv.org/abs/2506.09014}, 
}

@article{tang2024biocoderbenchmarkbioinformaticscode,
  author  = {Tang, Xiangru and Qian, Bill and Gao, Rick and Chen, Jiakang and Chen, Xinyun and Gerstein, Mark B.},
  title   = {{BioCoder}: a benchmark for bioinformatics code generation with large language models},
  journal = {Bioinformatics},
  volume  = {40},
  number  = {Supplement 1},
  pages   = {i266--i276},
  year    = {2024},
  doi     = {10.1093/bioinformatics/btae230},
  url     = {https://doi.org/10.1093/bioinformatics/btae230}
}

@misc{chen2025provablescalinglawstesttime,
      title={Provable Scaling Laws for the Test-Time Compute of Large Language Models}, 
      author={Yanxi Chen and Xuchen Pan and Yaliang Li and Bolin Ding and Jingren Zhou},
      year={2025},
      eprint={2411.19477},
      archivePrefix={arXiv},
      primaryClass={cs.CL},
      url={https://arxiv.org/abs/2411.19477}, 
}

@misc{shen2026faithcotbenchbenchmarkinginstancelevelfaithfulness,
      title={FaithCoT-Bench: Benchmarking Instance-Level Faithfulness of Chain-of-Thought Reasoning}, 
      author={Xu Shen and Song Wang and Zhen Tan and Laura Yao and Xinyu Zhao and Kaidi Xu and Xin Wang and Tianlong Chen},
      year={2026},
      eprint={2510.04040},
      archivePrefix={arXiv},
      primaryClass={cs.AI},
      url={https://arxiv.org/abs/2510.04040}, 
}

@inproceedings{reimers2019sentencebertsentenceembeddingsusing,
    title = "Sentence-{BERT}: Sentence Embeddings using {S}iamese {BERT}-Networks",
    author = "Reimers, Nils  and Gurevych, Iryna",
    editor = "Inui, Kentaro  and Jiang, Jing  and Ng, Vincent  and Wan, Xiaojun",
    booktitle = "Proceedings of the 2019 Conference on Empirical Methods in Natural Language Processing and the 9th International Joint Conference on Natural Language Processing ({EMNLP}-{IJCNLP})",
    month = nov,
    year = "2019",
    address = "Hong Kong, China",
    publisher = "Association for Computational Linguistics",
    url = "https://aclanthology.org/D19-1410/",
    doi = "10.18653/v1/D19-1410",
    pages = "3982--3992"
}

@article{chang2023surveyevaluationlargelanguage,
author = {Chang, Yupeng and Wang, Xu and Wang, Jindong and Wu, Yuan and Yang, Linyi and Zhu, Kaijie and Chen, Hao and Yi, Xiaoyuan and Wang, Cunxiang and Wang, Yidong and Ye, Wei and Zhang, Yue and Chang, Yi and Yu, Philip S. and Yang, Qiang and Xie, Xing},
title = {A Survey on Evaluation of Large Language Models},
year = {2024},
issue_date = {June 2024},
publisher = {Association for Computing Machinery},
address = {New York, NY, USA},
volume = {15},
number = {3},
issn = {2157-6904},
url = {https://doi.org/10.1145/3641289},
doi = {10.1145/3641289},
journal = {ACM Trans. Intell. Syst. Technol.},
month = mar,
articleno = {39},
numpages = {45}
}

@misc{zhang2020bertscoreevaluatingtextgeneration,
      title={BERTScore: Evaluating Text Generation with BERT}, 
      author={Tianyi Zhang and Varsha Kishore and Felix Wu and Kilian Q. Weinberger and Yoav Artzi},
      year={2020},
      eprint={1904.09675},
      archivePrefix={arXiv},
      primaryClass={cs.CL},
      url={https://arxiv.org/abs/1904.09675}, 
}

@misc{wang2020minilmdeepselfattentiondistillation,
      title={MiniLM: Deep Self-Attention Distillation for Task-Agnostic Compression of Pre-Trained Transformers}, 
      author={Wenhui Wang and Furu Wei and Li Dong and Hangbo Bao and Nan Yang and Ming Zhou},
      year={2020},
      eprint={2002.10957},
      archivePrefix={arXiv},
      primaryClass={cs.CL},
      url={https://arxiv.org/abs/2002.10957},
}

@misc{li_beyond_2026,
  title         = {Beyond Output Correctness: Benchmarking and Evaluating Large Language Model Reasoning in Coding Tasks}, 
  author        = {Li, Yuangang and Chen, Justin Tian Jin and Yu, Ethan and Hong, David and Ahmed, Iftekhar},
  year          = {2026},
  eprint        = {2604.12379},
  archivePrefix = {arXiv},
  primaryClass  = {cs.SE},
  url           = {https://arxiv.org/abs/2604.12379}, 
}

@inproceedings{wang-etal-2026-chain,
    title = "Chain-of-Thought as a Lens: Evaluating Structured Reasoning Alignment between Human Preferences and Large Language Models",
    author = "Wang, Boxuan  and
      Li, Zhuoyun  and
      Huang, Xinmiao  and
      Huang, Xiaowei  and
      Dong, Yi",
    editor = "Liakata, Maria  and
      Moreira, Viviane P.  and
      Zhang, Jiajun  and
      Jurgens, David",
    booktitle = "Proceedings of the 64th Annual Meeting of the {A}ssociation for {C}omputational {L}inguistics (Volume 1: Long Papers)",
    month = jul,
    year = "2026",
    address = "San Diego, California, United States",
    publisher = "Association for Computational Linguistics",
    url = "https://aclanthology.org/2026.acl-long.1834/",
    doi = "10.18653/v1/2026.acl-long.1834",
    pages = "39514--39530",
    ISBN = "979-8-89176-390-6"
}

@misc{zhang_steal_2026,
  title         = {How to Steal Reasoning Without Reasoning Traces}, 
  author        = {Tingwei Zhang and John X. Morris and Vitaly Shmatikov},
  year          = {2026},
  eprint        = {2603.07267},
  archivePrefix = {arXiv},
  primaryClass  = {cs.CR},
  url           = {https://arxiv.org/abs/2603.07267}, 
}

@misc{2024largelanguagemonkeys,
  author        = {Brown, Bradley and Juravsky, Jordan and Ehrlich, Ryan and Clark, Ronald and Le, Quoc V. and R{\'e}, Christopher and Mirhoseini, Azalia},
  title         = {Large Language Monkeys: Scaling Inference Compute with Repeated Sampling},
  year          = {2024},
  eprint        = {2407.21787},
  archivePrefix = {arXiv},
  primaryClass  = {cs.LG},
  url           = {https://arxiv.org/abs/2407.21787}
}

@inproceedings{NEURIPS2025_MeasuringFaithfulness,
 author = {Xiong, Zidi and Chen, Shan and Qi, Zhenting and Lakkaraju, Himabindu},
 booktitle = {Advances in Neural Information Processing Systems},
 doi = {10.52202/085713-4655},
 editor = {D. Belgrave and C. Zhang and H. Lin and R. Pascanu and P. Koniusz and M. Ghassemi and N. Chen},
 pages = {139438--139467},
 publisher = {Curran Associates, Inc.},
 title = {Measuring the Faithfulness of Thinking Drafts in Large Reasoning Models},
 url = {https://proceedings.neurips.cc/paper_files/paper/2025/file/cbd25a91123291348cc8407a38b75080-Paper-Conference.pdf},
 volume = {38, Main Conference},
 year = {2025}
}

@misc{wen_scaffolding_2025,
      title={Reasoning Scaffolding: Distilling the Flow of Thought from LLMs}, 
      author={Xiangyu Wen and Junhua Huang and Zeju Li and Min Li and Jianyuan Zhong and Zhijian Xu and Mingxuan Yuan and Yongxiang Huang and Qiang Xu},
      year={2025},
      eprint={2509.23619},
      archivePrefix={arXiv},
      primaryClass={cs.AI},
      url={https://arxiv.org/abs/2509.23619}, 
}

@misc{paul2024benchmarksmetricsevaluationscode,
      title={Benchmarks and Metrics for Evaluations of Code Generation: A Critical Review}, 
      author={Debalina Ghosh Paul and Hong Zhu and Ian Bayley},
      year={2024},
      eprint={2406.12655},
      archivePrefix={arXiv},
      primaryClass={cs.AI},
      url={https://arxiv.org/abs/2406.12655}, 
}

@misc{pathak2026filteredreasoningscoreevaluating,
      title={Filtered Reasoning Score: Evaluating Reasoning Quality on a Model's Most-Confident Traces}, 
      author={Manas Pathak and Xingyao Chen and Shuozhe Li and Amy Zhang and Liu Leqi},
      year={2026},
      eprint={2604.11996},
      archivePrefix={arXiv},
      primaryClass={cs.CL},
      url={https://arxiv.org/abs/2604.11996}, 
}

@misc{chen2021evaluatinglargelanguagemodels,
      title={Evaluating Large Language Models Trained on Code}, 
      author={Mark Chen and Jerry Tworek and Heewoo Jun and Qiming Yuan and Henrique Ponde de Oliveira Pinto and Jared Kaplan and Harri Edwards and Yuri Burda and Nicholas Joseph and Greg Brockman and Alex Ray and Raul Puri and Gretchen Krueger and Michael Petrov and Heidy Khlaaf and Girish Sastry and Pamela Mishkin and Brooke Chan and Scott Gray and Nick Ryder and Mikhail Pavlov and Alethea Power and Lukasz Kaiser and Mohammad Bavarian and Clemens Winter and Philippe Tillet and Felipe Petroski Such and Dave Cummings and Matthias Plappert and Fotios Chantzis and Elizabeth Barnes and Ariel Herbert-Voss and William Hebgen Guss and Alex Nichol and Alex Paino and Nikolas Tezak and Jie Tang and Igor Babuschkin and Suchir Balaji and Shantanu Jain and William Saunders and Christopher Hesse and Andrew N. Carr and Jan Leike and Josh Achiam and Vedant Misra and Evan Morikawa and Alec Radford and Matthew Knight and Miles Brundage and Mira Murati and Katie Mayer and Peter Welinder and Bob McGrew and Dario Amodei and Sam McCandlish and Ilya Sutskever and Wojciech Zaremba},
      year={2021},
      eprint={2107.03374},
      archivePrefix={arXiv},
      primaryClass={cs.LG},
      url={https://arxiv.org/abs/2107.03374}, 
}

@misc{pasquini2025llmmapfingerprintinglargelanguage,
      title={LLMmap: Fingerprinting For Large Language Models}, 
      author={Dario Pasquini and Evgenios M. Kornaropoulos and Giuseppe Ateniese},
      year={2025},
      eprint={2407.15847},
      archivePrefix={arXiv},
      primaryClass={cs.CR},
      url={https://arxiv.org/abs/2407.15847}, 
}

@misc{zhong2023agievalhumancentricbenchmarkevaluating,
      title={AGIEval: A Human-Centric Benchmark for Evaluating Foundation Models}, 
      author={Wanjun Zhong and Ruixiang Cui and Yiduo Guo and Yaobo Liang and Shuai Lu and Yanlin Wang and Amin Saied and Weizhu Chen and Nan Duan},
      year={2023},
      eprint={2304.06364},
      archivePrefix={arXiv},
      primaryClass={cs.CL},
      url={https://arxiv.org/abs/2304.06364}, 
}

@misc{rein2023gpqagraduatelevelgoogleproofqa,
      title={GPQA: A Graduate-Level Google-Proof Q\&A Benchmark}, 
      author={David Rein and Betty Li Hou and Asa Cooper Stickland and Jackson Petty and Richard Yuanzhe Pang and Julien Dirani and Julian Michael and Samuel R. Bowman},
      year={2023},
      eprint={2311.12022},
      archivePrefix={arXiv},
      primaryClass={cs.AI},
      url={https://arxiv.org/abs/2311.12022}, 
}

@misc{yue2024mmmumassivemultidisciplinemultimodal,
      title={MMMU: A Massive Multi-discipline Multimodal Understanding and Reasoning Benchmark for Expert AGI}, 
      author={Xiang Yue and Yuansheng Ni and Kai Zhang and Tianyu Zheng and Ruoqi Liu and Ge Zhang and Samuel Stevens and Dongfu Jiang and Weiming Ren and Yuxuan Sun and Cong Wei and Botao Yu and Ruibin Yuan and Renliang Sun and Ming Yin and Boyuan Zheng and Zhenzhu Yang and Yibo Liu and Wenhao Huang and Huan Sun and Yu Su and Wenhu Chen},
      year={2024},
      eprint={2311.16502},
      archivePrefix={arXiv},
      primaryClass={cs.CL},
      url={https://arxiv.org/abs/2311.16502}, 
}

@article{artstein-poesio-2008-survey,
    title = "Survey Article: Inter-Coder Agreement for Computational Linguistics",
    author = "Artstein, Ron  and Poesio, Massimo",
    journal = "Computational Linguistics",
    volume = "34",
    number = "4",
    year = "2008",
    url = "https://aclanthology.org/J08-4004/",
    doi = "10.1162/coli.07-034-R2",
    pages = "555--596"
}

@misc{wang2023selfconsistencyimproveschainthought,
      title={Self-Consistency Improves Chain of Thought Reasoning in Language Models}, 
      author={Xuezhi Wang and Jason Wei and Dale Schuurmans and Quoc Le and Ed Chi and Sharan Narang and Aakanksha Chowdhery and Denny Zhou},
      year={2023},
      eprint={2203.11171},
      archivePrefix={arXiv},
      primaryClass={cs.CL},
      url={https://arxiv.org/abs/2203.11171}, 
}

@inproceedings{papineni-etal-2002-bleu,
    title = "{B}leu: a Method for Automatic Evaluation of Machine Translation",
    author = "Papineni, Kishore  and
      Roukos, Salim  and
      Ward, Todd  and
      Zhu, Wei-Jing",
    editor = "Isabelle, Pierre  and
      Charniak, Eugene  and
      Lin, Dekang",
    booktitle = "Proceedings of the 40th Annual Meeting of the Association for Computational Linguistics",
    month = jul,
    year = "2002",
    address = "Philadelphia, Pennsylvania, USA",
    publisher = "Association for Computational Linguistics",
    url = "https://aclanthology.org/P02-1040/",
    doi = "10.3115/1073083.1073135",
    pages = "311--318"
}

@inproceedings{graham-baldwin-2014-testing,
    title = "Testing for Significance of Increased Correlation with Human Judgment",
    author = "Graham, Yvette  and
      Baldwin, Timothy",
    editor = "Moschitti, Alessandro  and
      Pang, Bo  and
      Daelemans, Walter",
    booktitle = "Proceedings of the 2014 Conference on Empirical Methods in Natural Language Processing ({EMNLP})",
    month = oct,
    year = "2014",
    address = "Doha, Qatar",
    publisher = "Association for Computational Linguistics",
    url = "https://aclanthology.org/D14-1020/",
    doi = "10.3115/v1/D14-1020",
    pages = "172--176"
}

@misc{akhtar2026aibenchmarksplateausystematic,
      title={When AI Benchmarks Plateau: A Systematic Study of Benchmark Saturation}, 
      author={Mubashara Akhtar and Anka Reuel and Prajna Soni and Sanchit Ahuja and Pawan Sasanka Ammanamanchi and Ruchit Rawal and Vilém Zouhar and Srishti Yadav and Chenxi Whitehouse and Dayeon Ki and Jennifer Mickel and Leshem Choshen and Marek Šuppa and Jan Batzner and Jenny Chim and Jeba Sania and Yanan Long and Hossein A. Rahmani and Christina Knight and Yiyang Nan and Jyoutir Raj and Yu Fan and Shubham Singh and Subramanyam Sahoo and Eliya Habba and Usman Gohar and Siddhesh Pawar and Robert Scholz and Arjun Subramonian and Jingwei Ni and Mykel Kochenderfer and Sanmi Koyejo and Mrinmaya Sachan and Stella Biderman and Zeerak Talat and Avijit Ghosh and Irene Solaiman},
      year={2026},
      eprint={2602.16763},
      archivePrefix={arXiv},
      primaryClass={cs.AI},
      url={https://arxiv.org/abs/2602.16763}, 
}

@misc{thrampoulidis2026advantageshapingsurrogatereward,
      title={Advantage Shaping as Surrogate Reward Maximization: Unifying Pass@K Policy Gradients}, 
      author={Christos Thrampoulidis and Sadegh Mahdavi and Wenlong Deng},
      year={2026},
      eprint={2510.23049},
      archivePrefix={arXiv},
      primaryClass={cs.LG},
      url={https://arxiv.org/abs/2510.23049}, 
}

@misc{kulal2019spocsearchbasedpseudocodecode,
      title={SPoC: Search-based Pseudocode to Code}, 
      author={Sumith Kulal and Panupong Pasupat and Kartik Chandra and Mina Lee and Oded Padon and Alex Aiken and Percy Liang},
      year={2019},
      eprint={1906.04908},
      archivePrefix={arXiv},
      primaryClass={cs.LG},
      url={https://arxiv.org/abs/1906.04908}, 
}

@inproceedings{Mitchell_2019, 
author = {Mitchell, Margaret and Wu, Simone and Zaldivar, Andrew and Barnes, Parker and Vasserman, Lucy and Hutchinson, Ben and Spitzer, Elena and Raji, Inioluwa Deborah and Gebru, Timnit},
title = {Model Cards for Model Reporting},
year = {2019},
isbn = {9781450361255},
publisher = {Association for Computing Machinery},
address = {New York, NY, USA},
url = {https://doi.org/10.1145/3287560.3287596},
doi = {10.1145/3287560.3287596},
booktitle = {Proceedings of the Conference on Fairness, Accountability, and Transparency},
pages = {220–229},
numpages = {10},
location = {Atlanta, GA, USA},
series = {FAT* '19}
}

@inproceedings{paul-etal-2024-making,
    title = "Making Reasoning Matter: Measuring and Improving Faithfulness of Chain-of-Thought Reasoning",
    author = "Paul, Debjit  and
      West, Robert  and
      Bosselut, Antoine  and
      Faltings, Boi",
    editor = "Al-Onaizan, Yaser  and
      Bansal, Mohit  and
      Chen, Yun-Nung",
    booktitle = "Findings of the Association for Computational Linguistics: EMNLP 2024",
    month = nov,
    year = "2024",
    address = "Miami, Florida, USA",
    publisher = "Association for Computational Linguistics",
    url = "https://aclanthology.org/2024.findings-emnlp.882/",
    doi = "10.18653/v1/2024.findings-emnlp.882",
    pages = "15012--15032"
}

@misc{pinhanez2025nondeterminismsmallllmsevidence,
      title={The Non-Determinism of Small LLMs: Evidence of Low Answer Consistency in Repetition Trials of Standard Multiple-Choice Benchmarks}, 
      author={Claudio Pinhanez and Paulo Cavalin and Cassia Sanctos and Marcelo Grave and Yago Primerano},
      year={2025},
      eprint={2509.09705},
      archivePrefix={arXiv},
      primaryClass={cs.CL},
      url={https://arxiv.org/abs/2509.09705}, 
}

@inproceedings{zeng-etal-2026-harnessing,
    title = "Harnessing Consistency for Robust Test-Time {LLM} Ensemble",
    author = "Zeng, Zhichen  and
      Yu, Qi  and
      Lin, Xiao  and
      Qiu, Ruizhong  and
      Ning, Xuying  and
      Wei, Tianxin  and
      Yan, Yuchen  and
      He, Jingrui  and
      Tong, Hanghang",
    editor = "Demberg, Vera  and
      Inui, Kentaro  and
      Marquez, Llu{\'i}s",
    booktitle = "Findings of the {A}ssociation for {C}omputational {L}inguistics: {EACL} 2026",
    month = mar,
    year = "2026",
    address = "Rabat, Morocco",
    publisher = "Association for Computational Linguistics",
    url = "https://aclanthology.org/2026.findings-eacl.182/",
    doi = "10.18653/v1/2026.findings-eacl.182",
    pages = "3528--3545",
    ISBN = "979-8-89176-386-9"
}

@inproceedings{patwardhan2024automatedconsistencyanalysisllms,
  title={Automated Consistency Analysis of {LLM}s},
  author={Aditya Patwardhan and Vivek Vaidya and Ashish Kundu},
  booktitle={2024 IEEE 6th International Conference on Trust, Privacy and Security in Intelligent Systems, and Applications (TPS-ISA)},
  year={2024},
  month=oct,
  publisher={IEEE},
  pages={118--127},
  doi={10.1109/TPS-ISA62245.2024.00023},
  url={https://doi.org/10.1109/TPS-ISA62245.2024.00023}
}

@inproceedings{aggarwal-etal-2023-lets,
  title = "Let{'}s Sample Step by Step: Adaptive-Consistency for Efficient Reasoning and Coding with {LLM}s",
  author = "Aggarwal, Pranjal and Madaan, Aman and Yang, Yiming and Mausam",
  editor = "Bouamor, Houda and Pino, Juan and Bali, Kalika",
  booktitle = "Proceedings of the 2023 Conference on Empirical Methods in Natural Language Processing",
  month = dec,
  year = "2023",
  address = "Singapore",
  publisher = "Association for Computational Linguistics",
  url = "https://aclanthology.org/2023.emnlp-main.761/",
  doi = "10.18653/v1/2023.emnlp-main.761",
  pages = "12375--12396"
}

@inproceedings{chen-etal-2024-self-para,
  title = "Self-Para-Consistency: Improving Reasoning Tasks at Low Cost for Large Language Models",
  author = "Chen, Wenqing and Wang, Weicheng and Chu, Zhixuan and Ren, Kui and Zheng, Zibin and Lu, Zhichao",
  editor = "Ku, Lun-Wei and Martins, Andre and Srikumar, Vivek",
  booktitle = "Findings of the Association for Computational Linguistics: ACL 2024",
  month = aug,
  year = "2024",
  address = "Bangkok, Thailand",
  publisher = "Association for Computational Linguistics",
  url = "https://aclanthology.org/2024.findings-acl.842/",
  doi = "10.18653/v1/2024.findings-acl.842",
  pages = "14162--14167"
}

@inproceedings{wan-etal-2025-reasoning,
  title = "Reasoning Aware Self-Consistency: Leveraging Reasoning Paths for Efficient {LLM} Sampling",
  author = "Wan, Guangya and Wu, Yuqi and Chen, Jie and Li, Sheng",
  editor = "Chiruzzo, Luis and Ritter, Alan and Wang, Lu",
  booktitle = "Proceedings of the 2025 Conference of the Nations of the Americas Chapter of the Association for Computational Linguistics: Human Language Technologies (Volume 1: Long Papers)",
  month = apr,
  year = "2025",
  address = "Albuquerque, New Mexico",
  publisher = "Association for Computational Linguistics",
  url = "https://aclanthology.org/2025.naacl-long.184/",
  doi = "10.18653/v1/2025.naacl-long.184",
  pages = "3613--3635",
  ISBN = "979-8-89176-189-6"
}

@inproceedings{gui-etal-2024-bonbon,
  title = "{BoNBoN} Alignment for Large Language Models and the Sweetness of Best-of-n Sampling",
  author = {Gui, Lin and G{\^a}rbacea, Cristina and Veitch, Victor},
  booktitle = {Advances in Neural Information Processing Systems},
  volume = {37},
  year = {2024},
  doi = {10.52202/079017-0094},
  url = {https://proceedings.neurips.cc/paper_files/paper/2024/hash/056521a35eacd9d2127b66a7d3c499c5-Abstract-Conference.html}
}

@inproceedings{sun-etal-2024-fast-best-of-n,
  title = {Fast Best-of-{N} Decoding via Speculative Rejection},
  author = {Sun, Hanshi and Haider, Momin and Zhang, Ruiqi and Yang, Huitao and Qiu, Jiahao and Yin, Ming and Wang, Mengdi and Bartlett, Peter L. and Zanette, Andrea},
  booktitle = {Advances in Neural Information Processing Systems},
  volume = {37},
  year = {2024},
  doi = {10.52202/079017-1025},
  url = {https://proceedings.neurips.cc/paper_files/paper/2024/hash/3950f6bf5c2eb7435ecf58eaa85cc8c2-Abstract-Conference.html}
}

@inproceedings{liu-etal-2024-self-contradictory,
  title = "Self-contradictory reasoning evaluation and detection",
  author = "Liu, Ziyi and Sanyal, Soumya and Lee, Isabelle and Du, Yongkang and Gupta, Rahul and Liu, Yang and Zhao, Jieyu",
  editor = "Al-Onaizan, Yaser and Bansal, Mohit and Chen, Yun-Nung",
  booktitle = "Findings of the Association for Computational Linguistics: EMNLP 2024",
  month = nov,
  year = "2024",
  address = "Miami, Florida, USA",
  publisher = "Association for Computational Linguistics",
  url = "https://aclanthology.org/2024.findings-emnlp.213/",
  doi = "10.18653/v1/2024.findings-emnlp.213",
  pages = "3725--3742"
}

@inproceedings{weng-etal-2023-large,
  title = "Large Language Models are Better Reasoners with Self-Verification",
  author = "Weng, Yixuan and Zhu, Minjun and Xia, Fei and Li, Bin and He, Shizhu and Liu, Shengping and Sun, Bin and Liu, Kang and Zhao, Jun",
  editor = "Bouamor, Houda and Pino, Juan and Bali, Kalika",
  booktitle = "Findings of the Association for Computational Linguistics: EMNLP 2023",
  month = dec,
  year = "2023",
  address = "Singapore",
  publisher = "Association for Computational Linguistics",
  url = "https://aclanthology.org/2023.findings-emnlp.167/",
  doi = "10.18653/v1/2023.findings-emnlp.167",
  pages = "2550--2575"
}

@inproceedings{hong-etal-2024-closer,
  title = "A Closer Look at the Self-Verification Abilities of Large Language Models in Logical Reasoning",
  author = "Hong, Ruixin and Zhang, Hongming and Pang, Xinyu and Yu, Dong and Zhang, Changshui",
  editor = "Duh, Kevin and Gomez, Helena and Bethard, Steven",
  booktitle = "Proceedings of the 2024 Conference of the North American Chapter of the Association for Computational Linguistics: Human Language Technologies (Volume 1: Long Papers)",
  month = jun,
  year = "2024",
  address = "Mexico City, Mexico",
  publisher = "Association for Computational Linguistics",
  url = "https://aclanthology.org/2024.naacl-long.52/",
  doi = "10.18653/v1/2024.naacl-long.52",
  pages = "900--925"
}

@inproceedings{nair-wang-2024-midgard,
  title = "{MIDGARD}: Self-Consistency Using Minimum Description Length for Structured Commonsense Reasoning",
  author = "Nair, Inderjeet and Wang, Lu",
  editor = "Ku, Lun-Wei and Martins, Andre and Srikumar, Vivek",
  booktitle = "Proceedings of the 62nd Annual Meeting of the Association for Computational Linguistics (Volume 1: Long Papers)",
  month = aug,
  year = "2024",
  address = "Bangkok, Thailand",
  publisher = "Association for Computational Linguistics",
  url = "https://aclanthology.org/2024.acl-long.380/",
  doi = "10.18653/v1/2024.acl-long.380",
  pages = "7047--7065"
}

@inproceedings{huang-etal-2024-uncertainty,
  title = "Uncertainty in Language Models: Assessment through Rank-Calibration",
  author = "Huang, Xinmeng and Li, Shuo and Yu, Mengxin and Sesia, Matteo and Hassani, Hamed and Lee, Insup and Bastani, Osbert and Dobriban, Edgar",
  editor = "Al-Onaizan, Yaser and Bansal, Mohit and Chen, Yun-Nung",
  booktitle = "Proceedings of the 2024 Conference on Empirical Methods in Natural Language Processing",
  month = nov,
  year = "2024",
  address = "Miami, Florida, USA",
  publisher = "Association for Computational Linguistics",
  url = "https://aclanthology.org/2024.emnlp-main.18/",
  doi = "10.18653/v1/2024.emnlp-main.18",
  pages = "284--312"
}

@inproceedings{cruz-etal-2024-risk-scores,
  title = {Evaluating language models as risk scores},
  author = {Cruz, Andr{\'e} F. and Hardt, Moritz and Mendler-D{\"u}nner, Celestine},
  booktitle = {Advances in Neural Information Processing Systems},
  volume = {37},
  year = {2024},
  doi = {10.52202/079017-3089},
  url = {https://proceedings.neurips.cc/paper_files/paper/2024/hash/b0a4b3e384b4554e65a47ad1f6b0310a-Abstract-Datasets_and_Benchmarks_Track.html}
}

@inproceedings{zhang-etal-2025-reasonerrank,
  title = "{R}easoner{R}ank: Redefining Language Model Evaluation with Ground-Truth-Free Ranking Frameworks",
  author = "Zhang, Jiamu and Yuan, Jiayi and Wen, Andrew and Le, Hoang Anh Duy and Chuang, Yu-Neng and Choi, Soo-Hyun and Chen, Rui and Hu, Xia",
  editor = "Che, Wanxiang and Nabende, Joyce and Shutova, Ekaterina and Pilehvar, Mohammad Taher",
  booktitle = "Findings of the Association for Computational Linguistics: ACL 2025",
  month = jul,
  year = "2025",
  address = "Vienna, Austria",
  publisher = "Association for Computational Linguistics",
  url = "https://aclanthology.org/2025.findings-acl.700/",
  doi = "10.18653/v1/2025.findings-acl.700",
  pages = "13623--13639",
  ISBN = "979-8-89176-256-5"
}

@misc{li_taxonomy_2026,
  title         = {Taxonomy and Consistency Analysis of Safety Benchmarks for AI Agents}, 
  author        = {Miles Q. Li and Benjamin C. M. Fung and Boyang Li and Heba Ismail and Farkhund Iqbal},
  year          = {2026},
  eprint        = {2605.16282},
  archivePrefix = {arXiv},
  primaryClass  = {cs.CY},
  url           = {https://arxiv.org/abs/2605.16282}, 
}

@misc{sander_detecting_2025,
  title         = {Detecting Benchmark Contamination Through Watermarking}, 
  author        = {Tom Sander and Pierre Fernandez and Saeed Mahloujifar and Alain Durmus and Chuan Guo},
  year          = {2025},
  eprint        = {2502.17259},
  archivePrefix = {arXiv},
  primaryClass  = {cs.CR},
  url           = {https://arxiv.org/abs/2502.17259}, 
}

@inproceedings{feng_optimal_2025,
title={Optimal Self-Consistency for Efficient Reasoning with Large Language Models},
author={Austin Feng and Marius Alonso and Ambroise Odonnat and Vasilii Feofanov and Ievgen Redko},
booktitle={NeurIPS 2025 Workshop on Efficient Reasoning},
year={2025},
url={https://openreview.net/forum?id=vVvcoF8Rz3}
}

@misc{chen_hardsecbench_2026,
  title         = {HardSecBench: Benchmarking the Security Awareness of LLMs for Hardware Code Generation}, 
  author        = {Qirui Chen and Jingxian Shuai and Shuangwu Chen and Shenghao Ye and Zijian Wen and Xufei Su and Jie Jin and Jiangming Li and Jun Chen and Xiaobin Tan and Jian Yang},
  year          = {2026},
  eprint        = {2601.13864},
  archivePrefix = {arXiv},
  primaryClass  = {cs.CR},
  url           = {https://arxiv.org/abs/2601.13864}, 
}

@misc{levi_simple_2024,
  title         = {A Simple Model of Inference Scaling Laws}, 
  author        = {Noam Levi},
  year          = {2024},
  eprint        = {2410.16377},
  archivePrefix = {arXiv},
  primaryClass  = {cs.LG},
  url           = {https://arxiv.org/abs/2410.16377}, 
}

@misc{twist_collapse_2026,
  title         = {Reasoning-Trace Collapse: Evaluating the Loss of Explicit Reasoning During Fine-Tuning}, 
  author        = {Lukas Twist and Helen Yannakoudakis and Jie M. Zhang},
  year          = {2026},
  eprint        = {2605.21127},
  archivePrefix = {arXiv},
  primaryClass  = {cs.CL},
  url           = {https://arxiv.org/abs/2605.21127}, 
}

@misc{aime25,
      title={American Invitational Mathematics Examination ({AIME}) 2025}, 
      author={Zhang, Yifan and {Math-AI Team}},
      year={2025},
      publisher={Hugging Face},
      url={https://huggingface.co/datasets/math-ai/aime25},
}

@misc{travieso2024analyticalapproachjaccardsimilarity,
      title={An Analytical Approach to the Jaccard Similarity Index}, 
      author={Gonzalo Travieso and Alexandre Benatti and Luciano da F. Costa},
      year={2024},
      eprint={2410.16436},
      archivePrefix={arXiv},
      primaryClass={physics.data-an},
      url={https://arxiv.org/abs/2410.16436}, 
}

@inproceedings{bonagiri2026stableval,
  title = {{STABLEVAL}: Disagreement-Aware and Stable Evaluation of {AI} Systems},
  author = {Bonagiri, Akash and Anderias, Gerard Janno and Patil, Saee and Lai, Angelina and Borkar, Devang and Kang, Gezheng and Gandhi, Ishant and Rafatirad, Setareh and Homayoun, Houman},
  booktitle = {Proceedings of the 43rd International Conference on Machine Learning},
  pages = {9039--9057},
  year = {2026},
  editor = {Zhang, Tong and Dudik, Miroslav and Jaggi, Martin and Agarwal, Alekh and Li, Sharon and Schuurmans, Dale and Zhu, Jerry and Berkenkamp, Felix and Dong, Hanze and Bietti, Alberto},
  volume = {306},
  series = {Proceedings of Machine Learning Research},
  month = {06--11 Jul},
  publisher = {PMLR},
  url = {https://proceedings.mlr.press/v306/bonagiri26a.html}
}

@misc{bonagiri2026causalflow,
  title = {{CausalFlow}: Causal Attribution and Counterfactual Repair for {LLM} Agent Failures},
  author = {Bonagiri, Akash and Borkar, Devang and Anderias, Gerard Janno and Rafatirad, Setareh and Homayoun, Houman},
  year = {2026},
  eprint = {2605.25338},
  archivePrefix = {arXiv},
  primaryClass = {cs.LG},
  doi = {10.48550/arXiv.2605.25338},
  url = {https://arxiv.org/abs/2605.25338}
}

@misc{bonagiri2025safer,
  title = {Towards Safer Social Media Platforms: Scalable and Performant Few-Shot Harmful Content Moderation Using Large Language Models},
  author = {Bonagiri, Akash and Li, Lucen and Oak, Rajvardhan and Babar, Zeerak and Wojcieszak, Magdalena and Chhabra, Anshuman},
  year = {2025},
  eprint = {2501.13976},
  archivePrefix = {arXiv},
  primaryClass = {cs.CL},
  doi = {10.48550/arXiv.2501.13976},
  url = {https://arxiv.org/abs/2501.13976}
}
\appendix
\section{Code and Dataset Availability}
\label{app:code-data}

\paragraph{Release.}
We release the \textit{Reasoning Fingerprints} dataset at
\url{https://huggingface.co/datasets/reasoning-fingerprints-anon/REASONING-FINGERPRINTS}
(anonymized for review; released 5 October 2026). It contains our traces for
AGIEval LSAT-AR, AIME 2025, and MMMU: 3{,}639 JSON files, one per
model--problem pair, holding 14{,}536 attempts by all sixteen models
(Table~\ref{tab:dataset}). Our GPQA Diamond traces are not included (see
\textit{License}).

The code is at \url{https://anonymous.4open.science/r/Submission-Code-43D9/}.
Its README documents the dataset schema and coverage and maps every table and
figure in this paper to the code and output file that produce it. The command
\texttt{make env \&\& make data \&\& make reproduce} installs dependencies, downloads the dataset, and regenerates
all tables and figures. All results in this paper include GPQA Diamond.
Because the public release does not, results that pool over benchmarks
(Tables~\ref{tab:human-validation}, \ref{tab:metric-metric},
\ref{tab:rpc-reasoning-mode}, \ref{tab:rpc-cost-var}, \ref{app:tab:coverage},
\ref{tab:psf-full-a}, and~\ref{tab:psf-full-b}; Figures~\ref{fig:rpc-sem-heatmap}--\ref{fig:rpc-l-heatmap}
and~\ref{fig:independence-scatter}; and
Section~\ref{sec:results-independence}) will differ somewhat when reproduced
from the public data alone, and the GPQA Diamond fits (Figure~\ref{fig:psf-gpqa})
cannot be reproduced. Results on the other benchmarks (Tables~\ref{tab:matched-pass1-rpc},
\ref{tab:psf-matched-pair}, and~\ref{tab:rpc-family-lsat}; Figures~\ref{fig:psf_fits}, \ref{fig:psf-aime}, \ref{fig:psf-mmmu}, and~\ref{fig:psf-gap-dist}) are
unaffected.

\paragraph{Schema.}
Files are organized as
\nolinkurl{data/<suite>/<benchmark>/<model>/<problem_idx>.json}. Each
record holds the problem text and gold answer (\texttt{problem},
\texttt{gold\_answer}) and, for each attempt:
\begin{itemize}\itemsep0pt
  \item the conversation (\texttt{messages}): the full prompt, the reasoning
        trace (\texttt{type=cot}), and the final response
        (\texttt{type=response});
  \item the extracted answer (\texttt{answers}) and correctness label
        (\texttt{correct}), the only input to PSF;
  \item cost, input and output tokens, and latency
        (\texttt{detailed\_costs}), used for Table~\ref{tab:rpc-cost-var}.
\end{itemize}
MMMU prompts embed the question images. The \texttt{cot} field holds the
reasoning text returned by the provider's API: raw reasoning for open-weight
models, and provider-written reasoning summaries for the OpenAI o-series and
GPT-5 models and the Gemini models.

\paragraph{License.}
The model outputs, human labels, and code are released under CC-BY-4.0. Benchmark questions keep their original terms: AGIEval
(MIT; questions from LSAC LSAT exams), AIME 2025 (\copyright\ Mathematical
Association of America), GPQA Diamond (CC-BY-4.0, with a request not to reveal
examples in plain text online), and MMMU (Apache-2.0). Because every trace
prompt contains the benchmark question, we honor the GPQA request by not
redistributing our GPQA Diamond traces. The embedding
model \texttt{all-MiniLM-L6-v2} is released under Apache-2.0.

\paragraph{Not included.}
\begin{itemize}\itemsep0pt
  \item GPQA Diamond traces (789 records, 3{,}156 attempts by four models),
        whose prompts contain the benchmark questions. All results in this
        paper were computed with them.
  \item Per-annotator human judgments. The 50 aggregated labels behind
        Table~\ref{tab:human-validation} are in the code repository
        (\texttt{human\_labels.csv}); 5 of the 50 pairs are from GPQA Diamond.
  \item Failed or refused attempts, and problems for which no attempt
        returned a reasoning trace. These were removed during cleaning, so
        13 records have fewer than four attempts.
  \item Hidden chain-of-thought, for providers that return only a summary.
  \item Run metadata beyond the model name: exact model snapshot, timestamp,
        seed, token limit, and reasoning-effort setting.
  \item Intermediate files (embeddings, merged tables), which the code
        regenerates.
\end{itemize}

\paragraph{Use of AI assistants.}
AI assistants were used for coding assistance and manuscript
editing and proofreading. All research design, analysis, and claims are the
authors'.

\section{Models and Benchmarks}
\label{app:models}

\subsection{Model Roster}
We evaluate sixteen models spanning seven developers. PSF, which requires only
per-attempt correctness, is computed over all sixteen. RPC, which requires
provider-returned reasoning text, is also computed over all sixteen models,
using the reasoning representation available for each model as described in
Section~\ref{sec:cot-exclusion}. Table~\ref{app:tab:models} lists the full roster
and indicates each model's inclusion in each instrument.

\begin{table}[h]
\centering
\small
\begin{tabular}{@{}llcc@{}}
\toprule
\textbf{Model} & \textbf{Developer} & \textbf{PSF} & \textbf{RPC} \\
\midrule
Claude 3.7 Sonnet & Anthropic & \checkmark & \checkmark \\
Claude 4 Opus     & Anthropic & \checkmark & \checkmark \\
Claude 4.5 Sonnet & Anthropic & \checkmark & \checkmark \\
Gemini 2.5 Pro    & Google    & \checkmark & \checkmark \\
Gemini 3 Preview  & Google    & \checkmark & \checkmark \\
DeepSeek-R1       & DeepSeek  & \checkmark & \checkmark \\
Grok-3-mini       & xAI       & \checkmark & \checkmark \\
MiniMax M2        & MiniMax   & \checkmark & \checkmark \\
Qwen3-235B        & Qwen      & \checkmark & \checkmark \\
Qwen3-30B         & Qwen      & \checkmark & \checkmark \\
\midrule
GPT-5             & OpenAI    & \checkmark & \checkmark \\
GPT-5-mini        & OpenAI    & \checkmark & \checkmark \\
GPT-5-nano        & OpenAI    & \checkmark & \checkmark \\
GPT-5.1           & OpenAI    & \checkmark & \checkmark \\
o4-mini           & OpenAI    & \checkmark & \checkmark \\
GPT-OSS-120B      & OpenAI    & \checkmark & \checkmark \\
\bottomrule
\end{tabular}
\caption{Model roster. PSF and RPC are computed over all sixteen models.
RPC uses the reasoning text returned by each provider, whose representation
may vary across models (Section~\ref{sec:cot-exclusion}).}
\label{app:tab:models}
\end{table}

\subsection{Benchmarks}
We use four reasoning benchmarks chosen to span distinct domains:
\begin{itemize}
  \item \textbf{Law:} AGIEval LSAT analytical reasoning (\texttt{agieval\_lsat\_ar})~\citep{zhong2023agievalhumancentricbenchmarkevaluating}.
  \item \textbf{Mathematics:} AIME 2025~\citep{aime25}.
  \item \textbf{Science:} GPQA Diamond~\citep{rein2023gpqagraduatelevelgoogleproofqa}.
  \item \textbf{Multimodal:} MMMU subsets~\citep{yue2024mmmumassivemultidisciplinemultimodal}
  (\texttt{accounting}, \texttt{clinical\_medicine}, \texttt{finance}).
\end{itemize}
Each problem is attempted four times per model under independent sampling.

All four attempts per problem use each provider's default decoding temperature
(we do not override the sampling temperature); for configurable chat models this
is temperature $1.0$, while certain reasoning models do not expose a configurable
temperature through their API. We use stochastic (non-greedy) decoding throughout,
since both instruments depend on variation across repeated attempts.

\subsection{Per-Benchmark Coverage}
Not every model has complete coverage on every benchmark, due to reasoning-text
availability and attempt completeness. Table~\ref{app:tab:coverage} reports, for
each instrument, the number of model-benchmark cells contributing to the
analysis.

\begin{table}[H]
\centering
\small
\begin{tabular}{@{}lcc@{}}
\toprule
\textbf{Benchmark} & \textbf{RPC cells} & \textbf{PSF fits} \\
\midrule
AGIEval LSAT-AR & 2{,}159 & 12 \\
AIME 2025       & 403   & 16 \\
GPQA Diamond    & 735   & 4 \\
MMMU (subsets)  & 701   & 9 \\
\midrule
\textbf{Total}  & 3{,}998 & 41 \\
\bottomrule
\end{tabular}
\caption{Per-benchmark coverage for each instrument. \textbf{RPC cells}: strict model--question rows with \textsc{RPC-L}, \textsc{RPC-S}, and \textsc{RPC-Sem} all defined. \textbf{PSF fits}: model--benchmark pairs with a fitted PSF curve. Both are computed from all generated traces, including GPQA Diamond, which is not in the public release (Appendix~\ref{app:code-data}). MMMU aggregates accounting, clinical medicine, and finance subsets.}
\label{app:tab:coverage}
\end{table}

\section{RPC Computation Details}
\label{app:rpc-details}

This appendix supplements Section~\ref{sec:results-validation} and
Section~\ref{sec:results-domain} with RPC metric definitions, domain heatmaps,
the strict-row filter, human-validation protocol, and supplementary breakdowns by
family and lexical consistency.

\begin{figure*}[!htbp]
  \centering
  \includegraphics[width=\textwidth]{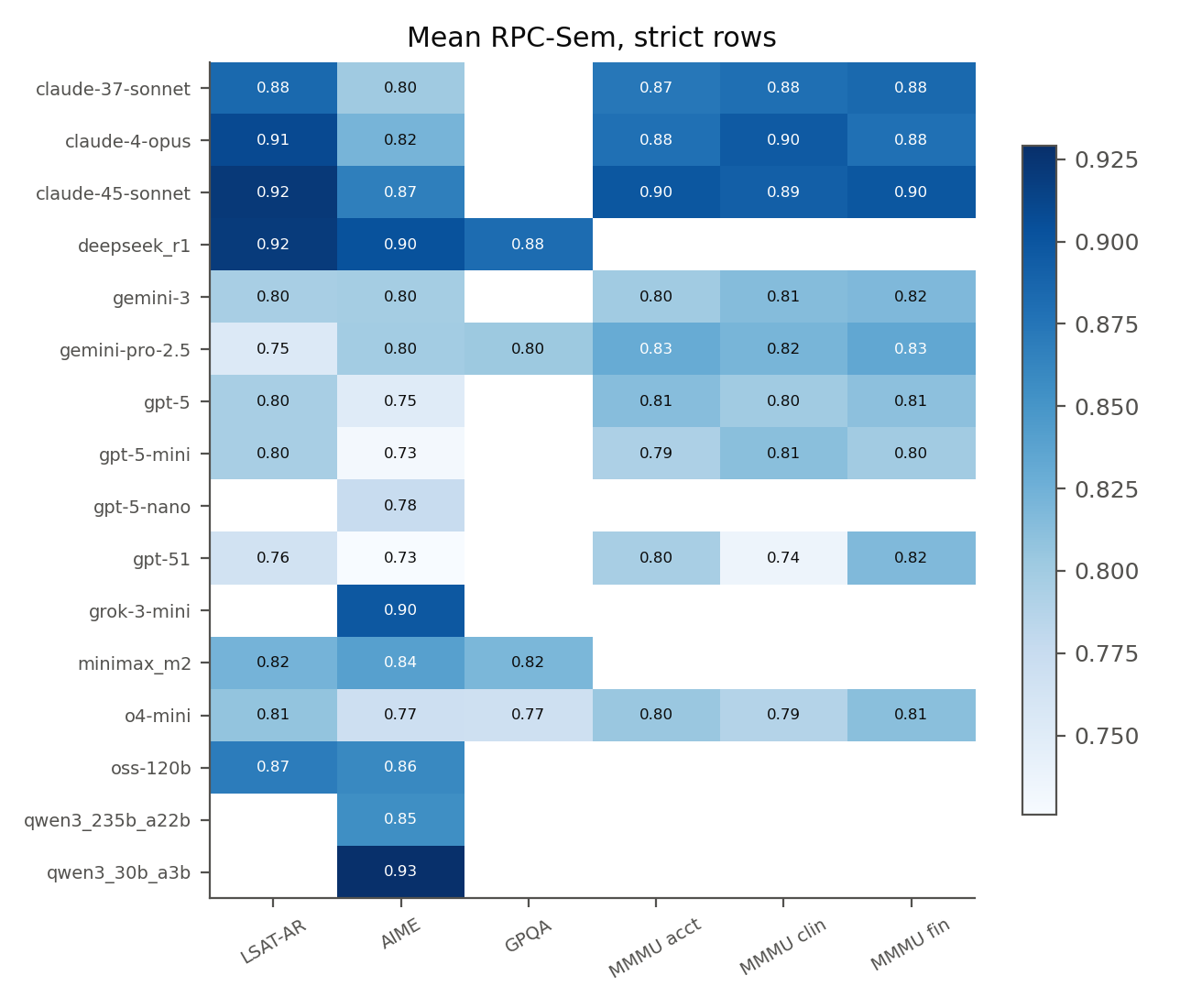}
  \caption{Domain-conditioned semantic path consistency (\textsc{RPC-Sem}) by model and benchmark. Each cell is mean \textsc{RPC-Sem} over strict model-question rows; blank cells indicate no strict coverage. The same model's consistency shifts across domains (e.g., law vs.\ math vs.\ GPQA vs.\ MMMU). Across models with coverage on $\ge 2$ benchmarks, mean within-model \textsc{RPC-Sem} range is 0.056 (max 0.091).}
  \label{fig:rpc-sem-heatmap}
\end{figure*}

\begin{figure*}[!htbp]
  \centering
  \includegraphics[width=\textwidth]{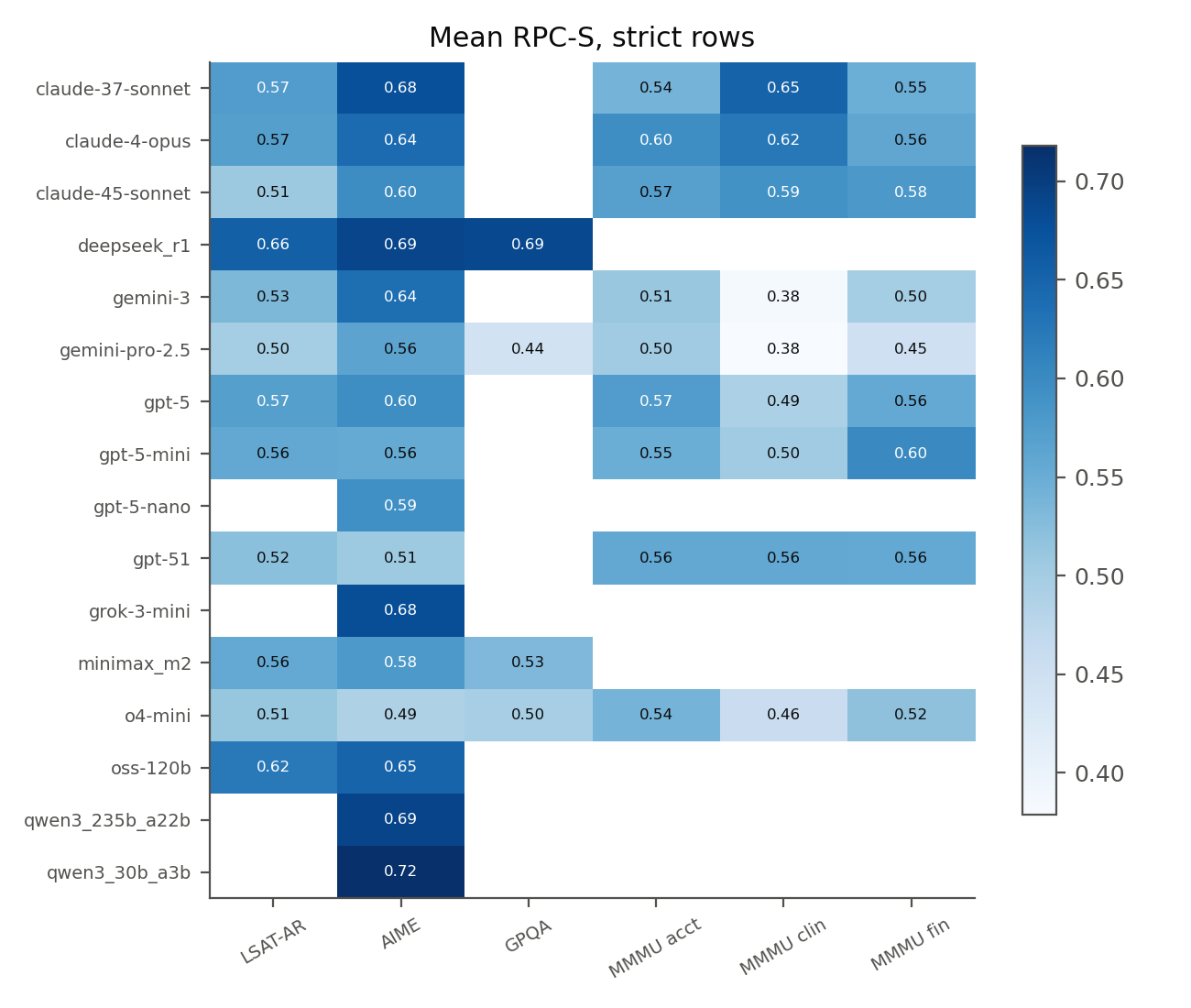}
  \caption{Structural path consistency (\textsc{RPC-S}) by model and benchmark. Structural consistency varies more across domains than semantic consistency: mean within-model range 0.10 (max 0.25 for Gemini-3).}
  \label{fig:rpc-s-heatmap}
\end{figure*}

\begin{figure*}[!htbp]
  \centering
  \includegraphics[width=\textwidth]{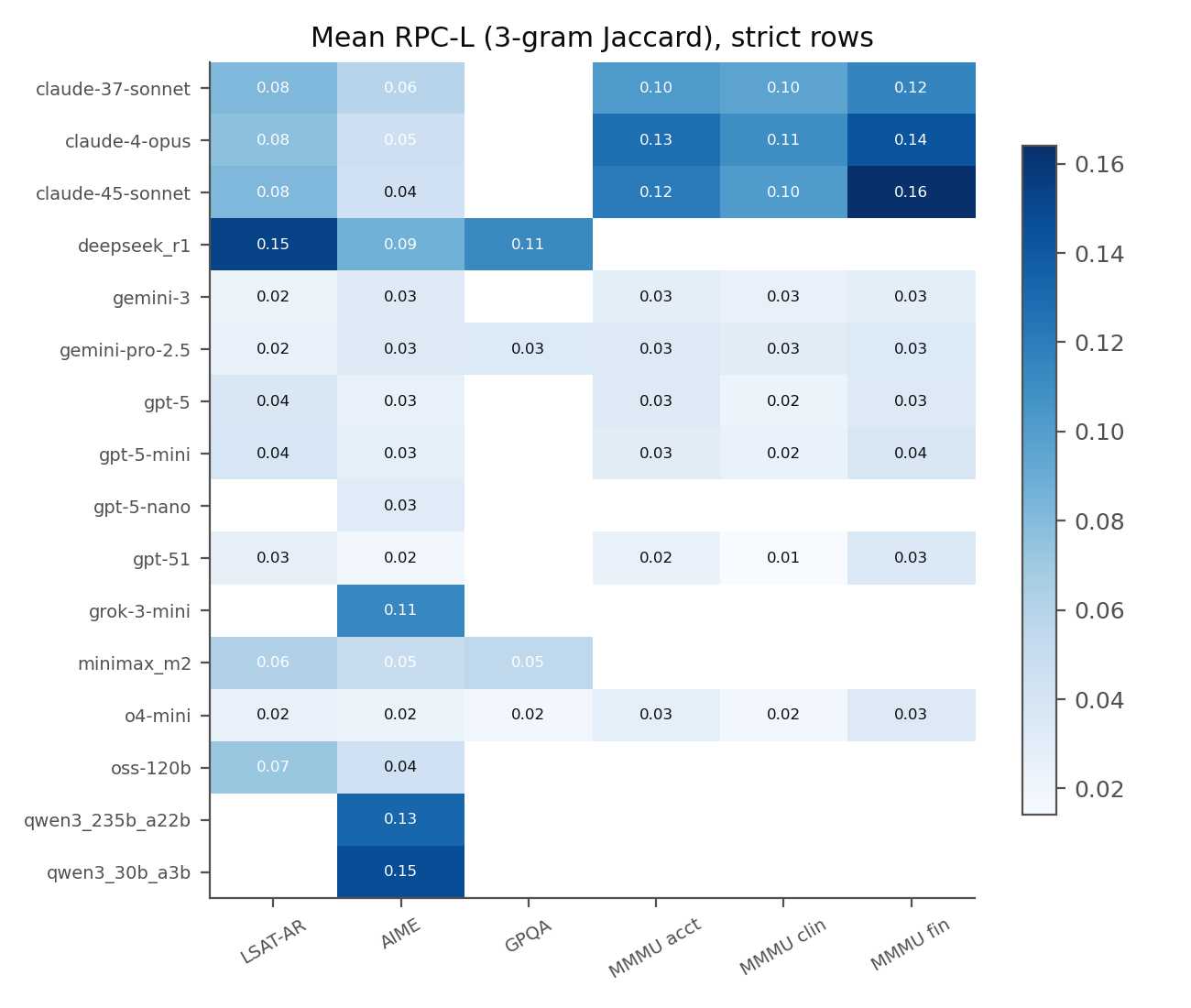}
  \caption{Lexical path consistency (\textsc{RPC-L}) by model and benchmark.
  \textsc{RPC-L} is the mean 6-pair Jaccard index of CoT word 3-grams, in $[0,1]$.}
  \label{fig:rpc-l-heatmap}
\end{figure*}

\paragraph{Human validation.}
We sampled $50$ trace pairs and collected human judgments of
whether the two paths take the same approach. Annotators were shown two complete
reasoning traces for the same problem and asked: ``Do these two solutions take the
same overall approach? Answer yes or no.'' No additional guidance or risk
disclaimer was provided, as annotators judged only model-generated traces over
public benchmarks. Annotators labeled independently, without discussing pairs with
one another. Each pair has a single yes/no label
(\texttt{human\_same\_approach\_mean} in the released file). Each pair's label is compared with the record-level \textsc{RPC} value
of the problem it came from (the mean over all six attempt pairs), not with the
similarity of the two traces shown; full results appear in
Table~\ref{tab:human-validation}. The largest observed association is between \textsc{RPC-Sem} and
human judgment at this scale (Spearman $\rho = 0.34$, $p = 0.017$).

The judgments were provided by researchers affiliated with the project as part of their research involvement. Annotators were members
of the research team: they knew the purpose of the study and that their judgments
would be used to validate the metrics, but labeling was based only on the two
traces shown. The $50$ labels are released with the code.

\paragraph{\textsc{RPC-L}.}
For each pair of traces, the Jaccard index of their sets of word $3$-grams
(lowercased, whitespace-split, first reasoning message of each attempt): the
number of $3$-grams the two traces share divided by the number in either. The
score lies in $[0,1]$ and, unlike a raw count of shared $3$-grams, is bounded, although it remains sensitive to trace length. \textsc{RPC-L} is the mean over the six pairs. Domain-level
lexical profiles are shown in Figure~\ref{fig:rpc-l-heatmap}.

\paragraph{\textsc{RPC-S}.}
Each trace is split into steps, each step is labeled with a step type, and
consecutive repeats are collapsed. Each pair of step-type sequences is scored by
the length of their longest common subsequence divided by the length of the longer
sequence, and \textsc{RPC-S} is the mean over the six pairs~\citep{hong-etal-2025-slim, lee-hockenmaier-2025-evaluating}.
Model-benchmark structural profiles are visualized in
Figure~\ref{fig:rpc-s-heatmap}.

\paragraph{\textsc{RPC-Sem}.}
Mean pairwise cosine similarity of the four attempt embeddings, using
\nolinkurl{sentence-transformers/all-MiniLM-L6-v2}~\citep{reimers2019sentencebertsentenceembeddingsusing, wang2020minilmdeepselfattentiondistillation}.
 Each attempt's assistant messages
(reasoning text followed by the final response) are concatenated and encoded once.
The encoder's maximum input length is 256 word pieces, and longer inputs are
truncated from the end. On strict rows the median attempt is about 2{,}300 word
pieces and 98.8\% of attempts exceed the limit, so the embedding covers roughly the
first 11\% of a typical attempt (from about 3\% for the model with the longest
traces to about 39\% for the shortest). This is why we describe \textsc{RPC-Sem} as
early-approach similarity. Cosine similarity lies in $[-1,1]$. Embeddings are L2-normalized, so it equals
the dot product. Domain-level semantic profiles appear in
Figure~\ref{fig:rpc-sem-heatmap}.

\paragraph{Strict rows.}
All metric-metric correlations (Table~\ref{tab:metric-metric}) and pooled
analyses in Section~\ref{sec:results-null} are computed on the \emph{strict} set
of $n = 3{,}998$ model-question cells for which all three RPC axes are defined.
Human-validation correlations (Table~\ref{tab:human-validation}) use the $50$
labeled pairs, each joined to its model-question row by source file.

\paragraph{Family profiles on AGIEval LSAT-AR.}
Table~\ref{tab:rpc-family-lsat} reports mean \textsc{RPC-Sem} by provider family
on the law benchmark, complementing the reasoning-mode breakdown in
Table~\ref{tab:rpc-reasoning-mode}.

\begin{table}[H]
\centering
\small
\begin{tabular}{lcc}
\toprule
\textbf{Family} & \textbf{Mean \textsc{RPC-Sem}} & \textbf{$n$ (cells)} \\
\midrule
DeepSeek  & 0.920 & 230 \\
Anthropic & 0.905 & 690 \\
MiniMax   & 0.822 & 228 \\
OpenAI    & 0.796 & 749 \\
Google    & 0.759 & 262 \\
\bottomrule
\end{tabular}
\caption{Mean \textsc{RPC-Sem} by model family on AGIEval LSAT-AR. Row counts are model-question cells, not number of models. OpenAI-family RPC is computed using the reasoning text returned by the provider; reasoning-text representations may vary across providers (see limitations).}
\label{tab:rpc-family-lsat}
\end{table}

\section{PSF Fitting Details}
\label{app:psf-details}

\begin{figure*}[!htbp]
  \centering
  \includegraphics[width=\textwidth]{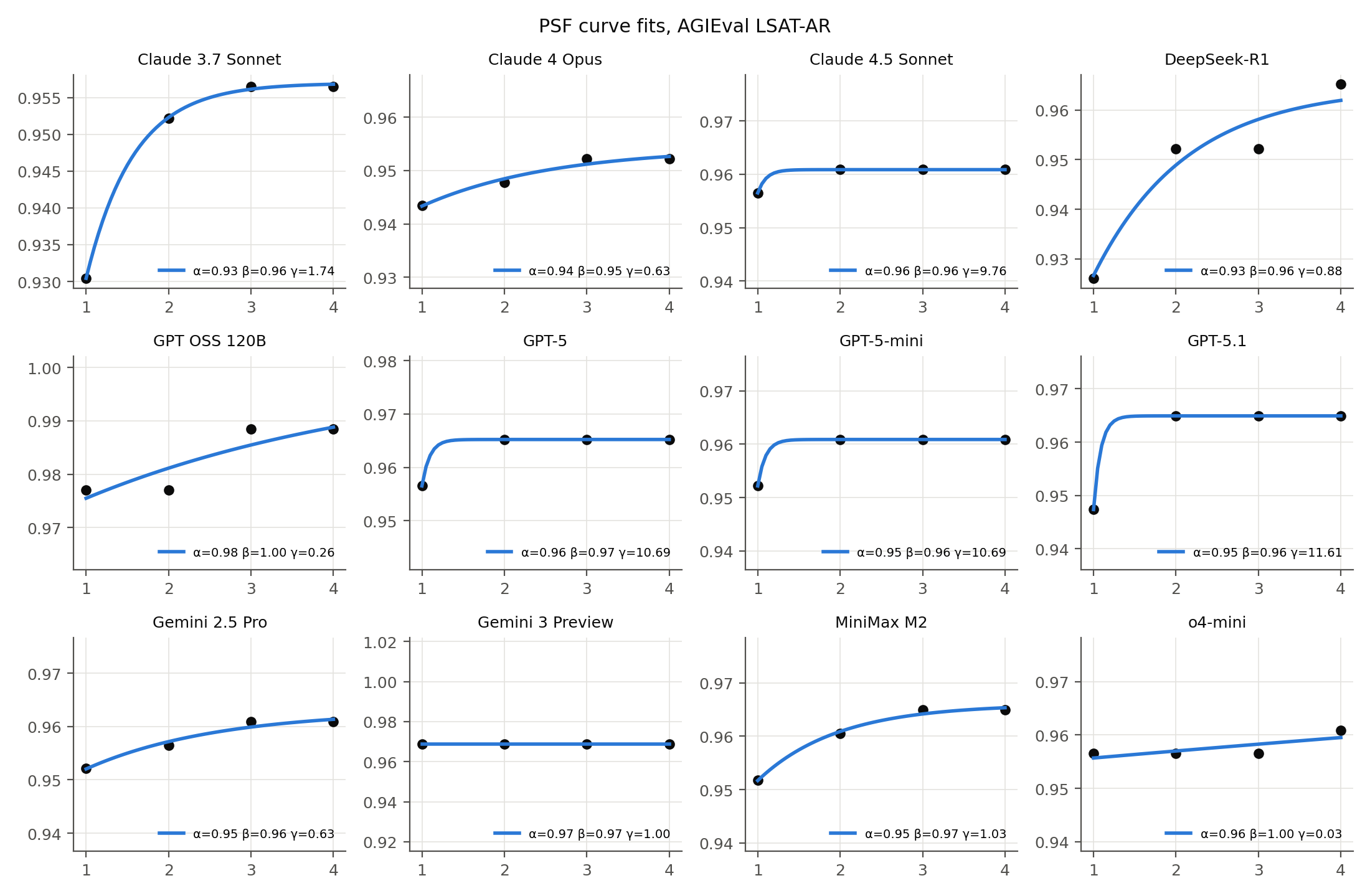}
  \caption{PSF curve fits on AGIEval LSAT-AR. Empirical Pass@$k$ for $k=1\ldots4$
  (points) and the fitted three-parameter curve (Equation~\ref{eq:psf}) for each
  model on this benchmark.}
  \label{fig:psf_fits}
\end{figure*}

\begin{figure*}[!htbp]
  \centering
  \includegraphics[width=\textwidth]{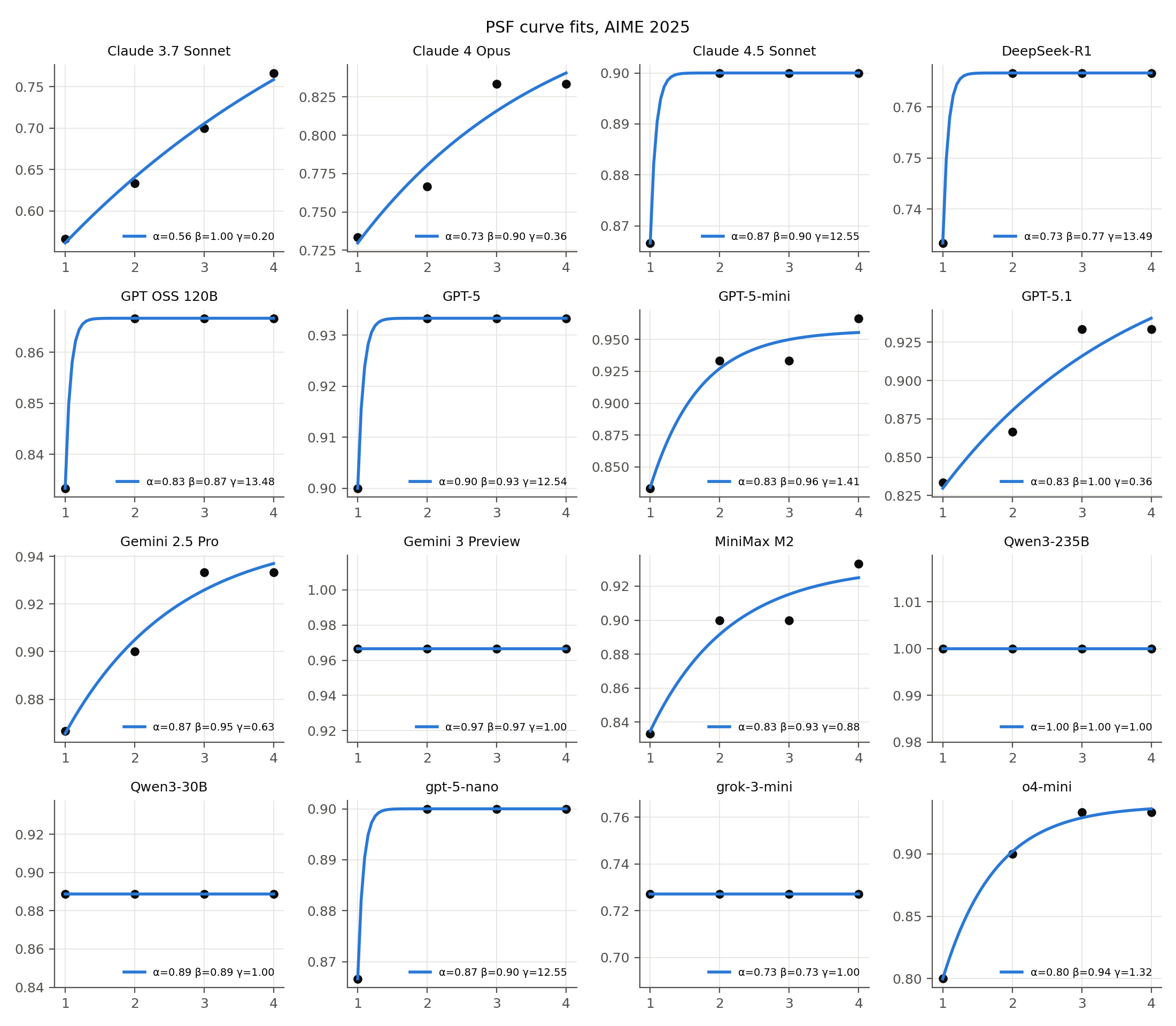}
  \caption{PSF curve fits on AIME~2025 (same notation as
  Figure~\ref{fig:psf_fits}).}
  \label{fig:psf-aime}
\end{figure*}

\begin{figure*}[!htbp]
  \centering
  \includegraphics[width=\textwidth]{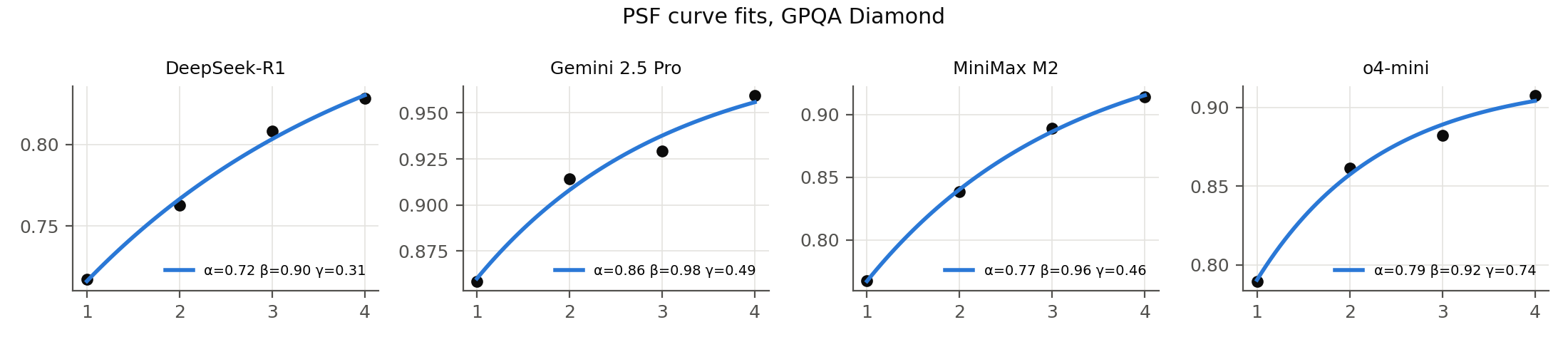}
  \caption{PSF curve fits on GPQA Diamond (same notation as
  Figure~\ref{fig:psf_fits}).}
  \label{fig:psf-gpqa}
\end{figure*}

\begin{figure*}[!htbp]
  \centering
  \includegraphics[width=\textwidth]{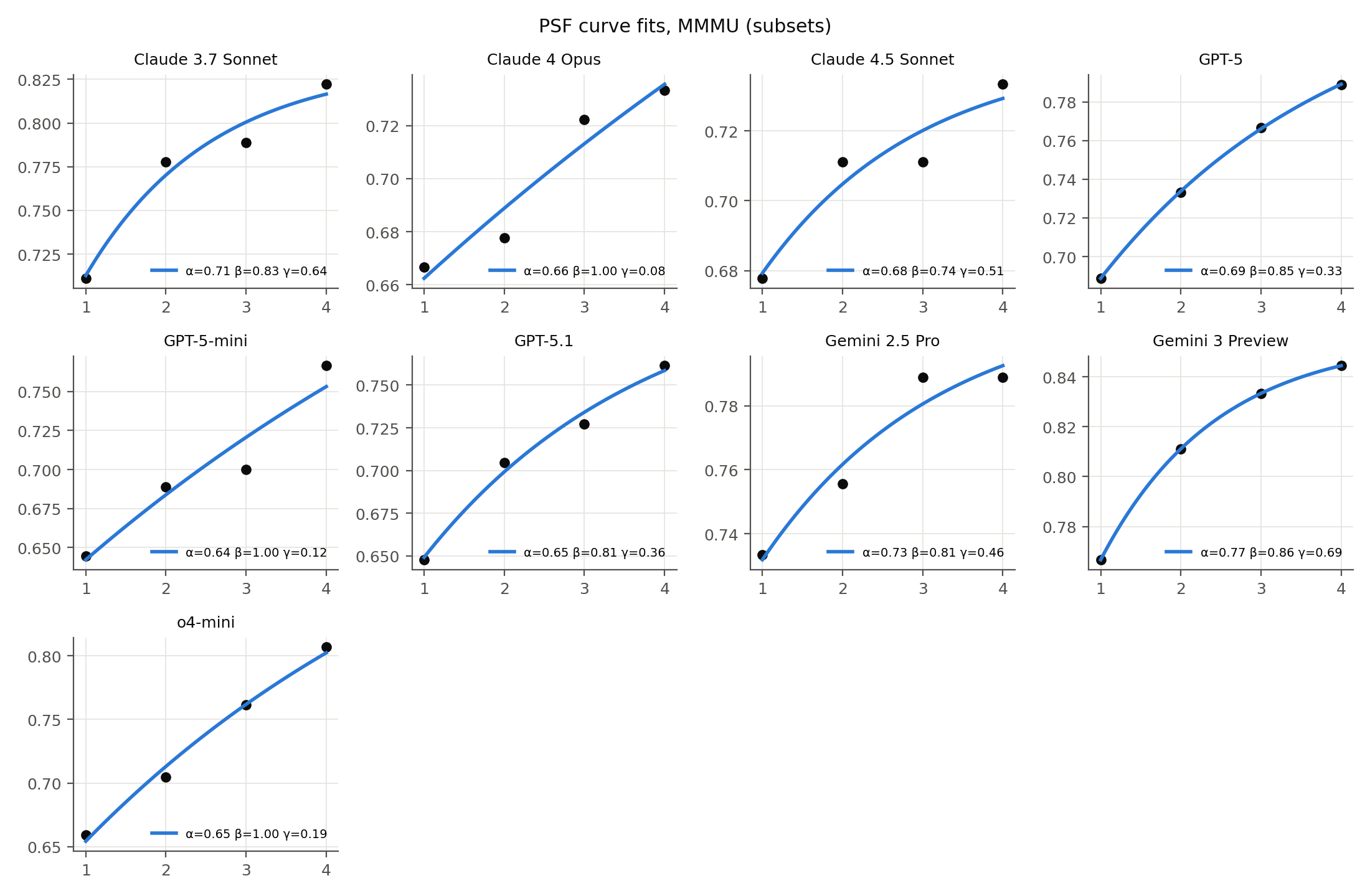}
  \caption{PSF curve fits on MMMU subsets (same notation as
  Figure~\ref{fig:psf_fits}). Mean $R^2 = 0.96$ over all 41 model-benchmark
  fits in this appendix.}
  \label{fig:psf-mmmu}
\end{figure*}

\begin{figure*}[!htbp]
  \centering
  \includegraphics[width=\textwidth]{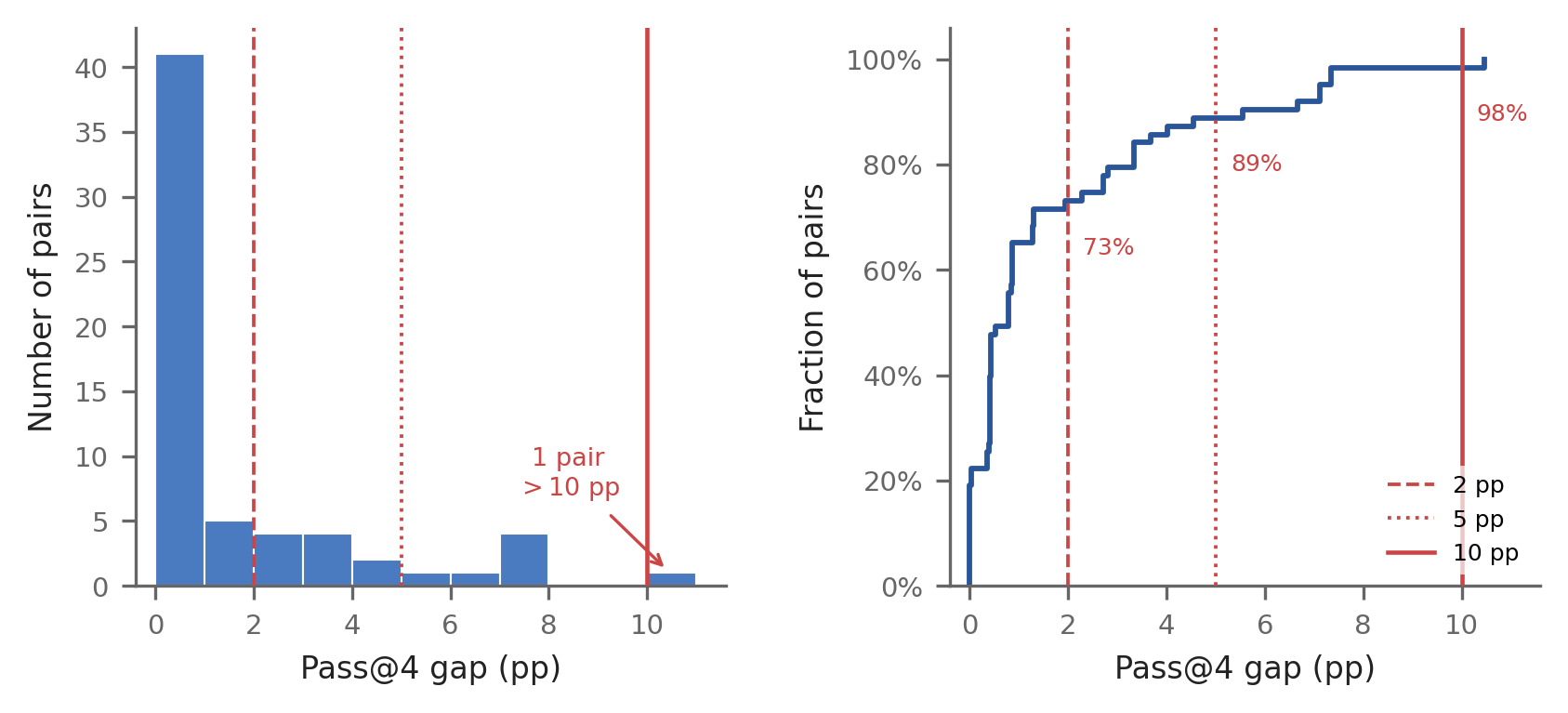}
  \caption{Distribution of Pass@4 gaps across all 63 qualifying matched-Pass@1 pairs
  ($|\Delta\text{Pass@1}| \le 0.02$). \textit{Left}: histogram of gap magnitudes in
  percentage points; \textit{right}: empirical CDF. Dashed, dotted, and solid red
  lines mark the 2, 5, and 10 pp thresholds respectively. Large gaps are rare:
  27.0\% of pairs exceed 2 pp, 11.1\% exceed 5 pp, and only 1.6\% (a single pair,
  GPT-OSS-120B vs.\ GPT-5-mini on AIME) exceed 10 pp. The median gap is
  0.79 pp, confirming that large Pass@4 divergence at matched Pass@1 is
  concentrated rather than pervasive.}
  \label{fig:psf-gap-dist}
\end{figure*}

\begin{figure*}[!htbp]
  \centering
  \includegraphics[width=\textwidth]{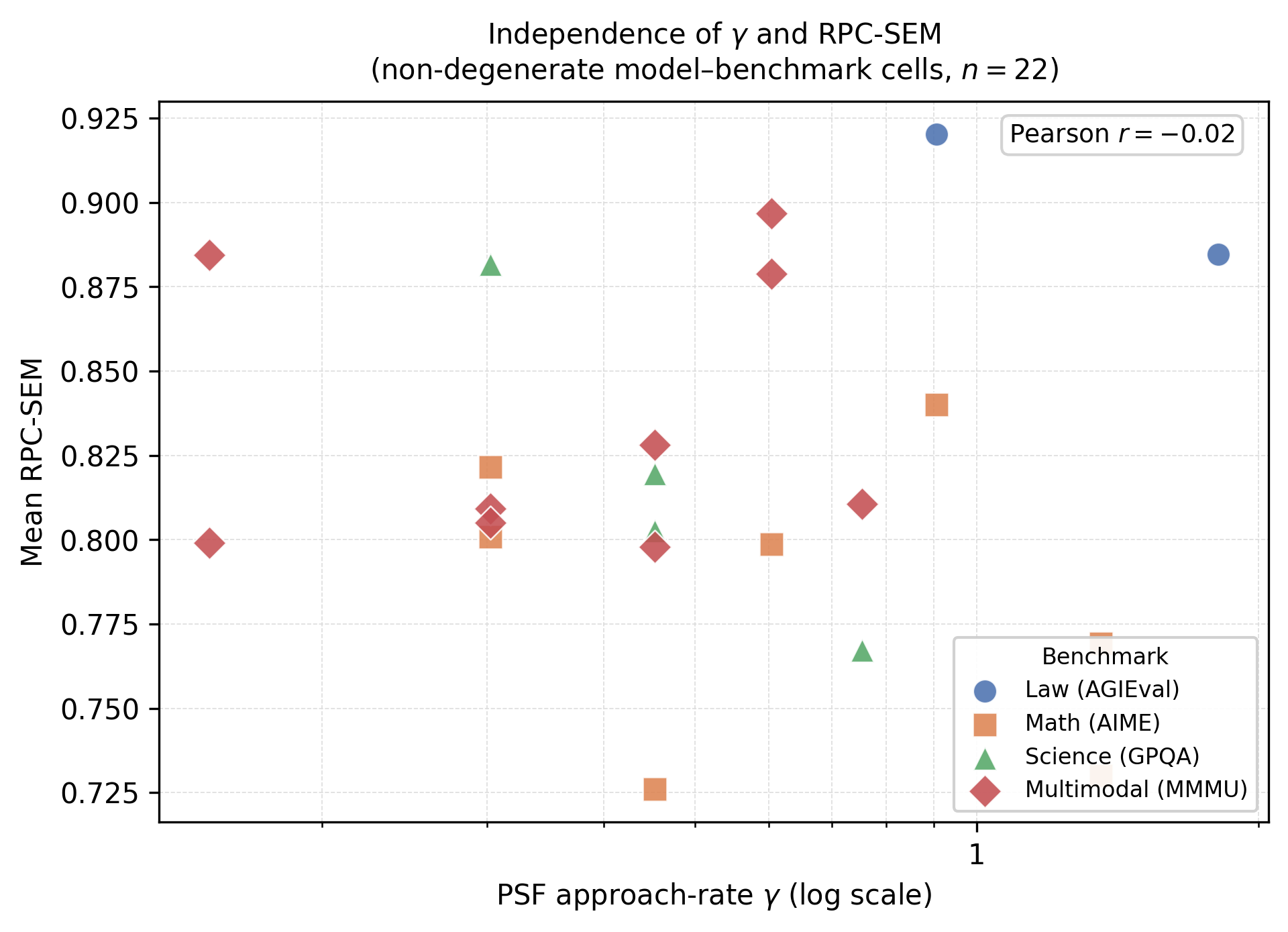}
  \caption{%
    Association of PSF approach-rate $\gamma$ and semantic reasoning
    consistency \textsc{RPC-Sem}.
    Each point is one model-benchmark cell (non-degenerate fits only;
    $n = 22$ cells); the $x$-axis is log-scaled because $\gamma$ spans
    several orders of magnitude.
    The near-zero Pearson $r$ (annotated on plot; absolute value
    $\le 0.13$ across all \textsc{RPC} axes) confirms that reasoning-path
    consistency and sampling trajectory are weakly linearly associated in the analyzed subset
    dimensions of model behavior: a model can be highly consistent yet
    saturate quickly, or inconsistent yet keep improving with additional
    samples.%
  }
  \label{fig:independence-scatter}
\end{figure*}

For the parameter tables (Tables~\ref{tab:psf-full-a} and~\ref{tab:psf-full-b}),
$\alpha$ is fixed to empirical Pass@1, $\beta \in [0,1]$ is fit by least squares,
and $\gamma$ is chosen by exhaustive search over 200 evenly spaced values in
$[0.001, 30]$. The curves in Figures~\ref{fig:psf_fits}--\ref{fig:psf-mmmu} are
fit with non-linear least squares (SciPy \texttt{curve\_fit}, trust-region
reflective) with $\alpha,\beta \in [0,1]$ and $\gamma > 0$, so their $\gamma$
values can differ from the tables, most for nearly flat curves.
Of $41$ fits, $22$ are non-degenerate under the criteria in
Section~\ref{sec:psf} ($|\alpha-\beta| > 0.02$, $\gamma$ not at the optimizer
boundary, $\ge 30$ problems). Mean $R^2$ is $0.96$ over all fits and $0.96$ over
the non-degenerate subset, with every non-degenerate fit exceeding $0.90$.
Degenerate fits arise predominantly when accuracy is near-constant across $k$, so
that the curve is underdetermined; we exclude these from interpretive claims.
Figures~\ref{fig:psf_fits}, \ref{fig:psf-aime}, \ref{fig:psf-gpqa}, and~\ref{fig:psf-mmmu}
plot empirical and fitted Pass@$k$ curves by benchmark; Figure~\ref{fig:psf-gap-dist}
summarizes matched-Pass@1 Pass@4 gaps; and Figure~\ref{fig:independence-scatter}
visualizes association between PSF approach rate and \textsc{RPC-Sem}.

Full fitted parameters appear in Tables~\ref{tab:psf-full-a} and~\ref{tab:psf-full-b}.

\begin{table*}[t]
\centering
\footnotesize
\setlength{\tabcolsep}{5pt}
\begin{tabular}{p{2.8cm}lrccccc}
\toprule
\textbf{Model} & \textbf{Bench.} & $n$ & $\alpha$ & $\beta$ & $\gamma$ & $R^2$ & \textbf{ND} \\
\midrule
Claude 3.7 Sonnet  & AGIEval & 230 & 0.930 & 0.957 & 1.810             & 0.999 & $\surd$ \\
Claude 3.7 Sonnet  & AIME    &  30 & 0.567 & 0.880 & 0.302             & 0.978 & $\surd$ \\
Claude 3.7 Sonnet  & MMMU    &  90 & 0.711 & 0.838 & 0.604             & 0.964 & $\surd$ \\
\midrule
Claude 4 Opus      & AGIEval & 230 & 0.943 & 0.954 & 0.604             & 0.969 &            \\
Claude 4 Opus      & AIME    &  30 & 0.733 & 0.914 & 0.302             & 0.923 & $\surd$ \\
Claude 4 Opus      & MMMU    &  90 & 0.667 & 0.849 & 0.152             & 0.915 & $\surd$ \\
\midrule
Claude 4.5 Sonnet  & AGIEval & 230 & 0.957 & 0.961 & 29.849            & 1.000 &            \\
Claude 4.5 Sonnet  & AIME    &  30 & 0.867 & 0.900 & $30.0^{\dagger}$  & 1.000 &            \\
Claude 4.5 Sonnet  & MMMU    &  90 & 0.678 & 0.739 & 0.604             & 0.910 & $\surd$ \\
\midrule
DeepSeek-R1        & AGIEval & 230 & 0.926 & 0.964 & 0.905             & 0.929 & $\surd$ \\
DeepSeek-R1        & AIME    &  30 & 0.733 & 0.767 & $30.0^{\dagger}$  & 1.000 &            \\
DeepSeek-R1        & GPQA    & 198 & 0.717 & 0.907 & 0.302             & 0.994 & $\surd$ \\
\midrule
Gemini 3           & AGIEval &  32 & 0.969 & 0.969 & $0.001^{\dagger}$ & 1.000 &            \\
Gemini 3           & AIME    &  30 & 0.967 & 0.967 & $0.001^{\dagger}$ & 1.000 &            \\
Gemini 3           & MMMU    &  90 & 0.767 & 0.853 & 0.755             & 0.999 & $\surd$ \\
\midrule
Gemini 2.5 Pro     & AGIEval & 230 & 0.952 & 0.963 & 0.604             & 0.969 &            \\
Gemini 2.5 Pro     & AIME    &  30 & 0.867 & 0.951 & 0.604             & 0.969 & $\surd$ \\
Gemini 2.5 Pro     & GPQA    & 198 & 0.859 & 0.991 & 0.453             & 0.976 & $\surd$ \\
Gemini 2.5 Pro     & MMMU    &  90 & 0.733 & 0.813 & 0.453             & 0.944 & $\surd$ \\
\bottomrule
\end{tabular}
\caption{Full PSF parameter table, rows 1-19 (continued in Table~\ref{tab:psf-full-b}).
$\alpha$: Pass@1; $\beta$: fitted asymptote; $\gamma$: approach rate.
ND ($\surd$) = non-degenerate fit ($|\alpha-\beta|>0.02$, $\gamma$ not at
optimizer boundary, $n\ge30$). $^{\dagger}\gamma$ at optimizer boundary
(${\approx}0$ or ${\approx}30$).}
\label{tab:psf-full-a}
\end{table*}

\begin{table*}[t]
\centering
\footnotesize
\setlength{\tabcolsep}{5pt}
\begin{tabular}{p{2.8cm}lrccccc}
\toprule
\textbf{Model} & \textbf{Bench.} & $n$ & $\alpha$ & $\beta$ & $\gamma$ & $R^2$ & \textbf{ND} \\
\midrule
GPT-5              & AGIEval & 230 & 0.957 & 0.965 & $30.0^{\dagger}$  & 1.000 &            \\
GPT-5              & AIME    &  30 & 0.900 & 0.933 & $30.0^{\dagger}$  & 1.000 &            \\
GPT-5              & MMMU    &  90 & 0.689 & 0.858 & 0.302             & 1.000 & $\surd$ \\
\midrule
GPT-5-mini         & AGIEval & 230 & 0.952 & 0.961 & $30.0^{\dagger}$  & 1.000 &            \\
GPT-5-mini         & AIME    &  30 & 0.833 & 0.958 & 1.358             & 0.956 & $\surd$ \\
GPT-5-mini         & MMMU    &  90 & 0.644 & 0.939 & 0.152             & 0.911 & $\surd$ \\
\midrule
GPT-5-nano         & AIME    &  30 & 0.862 & 0.897 & $30.0^{\dagger}$  & 1.000 &            \\
\midrule
GPT-5.1            & AGIEval & 228 & 0.947 & 0.965 & $30.0^{\dagger}$  & 1.000 &            \\
GPT-5.1            & AIME    &  30 & 0.833 & 0.974 & 0.453             & 0.920 & $\surd$ \\
GPT-5.1            & MMMU    &  88 & 0.648 & 0.794 & 0.453             & 0.986 & $\surd$ \\
\midrule
Grok-3-mini        & AIME    &   8 & 1.000 & 1.000 & $0.001^{\dagger}$ & 1.000 &            \\
\midrule
MiniMax M2         & AGIEval & 228 & 0.952 & 0.966 & 1.056             & 0.992 &            \\
MiniMax M2         & AIME    &  30 & 0.833 & 0.931 & 0.905             & 0.929 & $\surd$ \\
MiniMax M2         & GPQA    & 198 & 0.768 & 0.966 & 0.453             & 0.999 & $\surd$ \\
\midrule
o4-mini            & AGIEval & 230 & 0.957 & 0.964 & 0.152             & 0.470 &            \\
o4-mini            & AIME    &  30 & 0.800 & 0.938 & 1.358             & 0.997 & $\surd$ \\
o4-mini            & GPQA    & 195 & 0.790 & 0.917 & 0.755             & 0.990 & $\surd$ \\
o4-mini            & MMMU    &  88 & 0.659 & 0.891 & 0.302             & 0.974 & $\surd$ \\
\midrule
GPT-OSS-120B       & AGIEval &  84 & 0.976 & 0.996 & 0.302             & 0.751 &            \\
GPT-OSS-120B       & AIME    &  30 & 0.828 & 0.862 & $30.0^{\dagger}$  & 1.000 &            \\
\midrule
Qwen3-235B         & AIME    &   6 & 1.000 & 1.000 & $0.001^{\dagger}$ & 1.000 &            \\
Qwen3-30B          & AIME    &   6 & 1.000 & 1.000 & $0.001^{\dagger}$ & 1.000 &            \\
\bottomrule
\end{tabular}
\caption{Full PSF parameter table, rows 20-41 (continued from Table~\ref{tab:psf-full-a}).
See Table~\ref{tab:psf-full-a} caption for column definitions. Of 41 total fits,
22 are non-degenerate (ND~$=$~$\surd$); mean $R^2 = 0.96$ over both subsets.}
\label{tab:psf-full-b}
\end{table*}

\end{document}